\documentclass[lettersize,journal]{IEEEtran}

\usepackage{amsmath,amsfonts,bm,amssymb,amsthm}
\usepackage{algorithm}
\usepackage{algpseudocode}
\usepackage{array}
\usepackage{mathtools}
\usepackage[caption=false,font=normalsize,labelfont=sf,textfont=sf]{subfig}
\usepackage{textcomp}
\usepackage{stfloats}
\usepackage{url}
\usepackage{verbatim}
\usepackage{graphicx}
\usepackage{cite}
\def\1{\bm{1}}

\def\vzero{{\bm{0}}}
\def\mzero{{\bm{0}}}
\def\vone{{\bm{1}}}

\def\vnu{{\bm{\nu}}}
\def\vxi{{\bm{\xi}}}

\def\vomega{{\bm{\omega}}}

\def\va{{\bm{a}}}

\def\ve{{\bm{e}}}
\def\vf{{\bm{f}}}
\def\vg{{\bm{g}}}

\def\vp{{\bm{p}}}
\def\vq{{\bm{q}}}

\def\vs{{\bm{s}}}

\def\vu{{\bm{u}}}
\def\vv{{\bm{v}}}
\def\vw{{\bm{w}}}
\def\vx{{\bm{x}}}

\def\vz{{\bm{z}}}

\def\mB{{\bm{B}}}

\def\mI{{\bm{I}}}
\def\mJ{{\bm{J}}}

\def\mM{{\bm{M}}}

\def\mT{{\bm{T}}}

\DeclareMathAlphabet{\mathsfit}{\encodingdefault}{\sfdefault}{m}{sl}
\SetMathAlphabet{\mathsfit}{bold}{\encodingdefault}{\sfdefault}{bx}{n}

\def\gA{{\mathcal{A}}}

\def\gG{{\mathcal{G}}}
\def\gH{{\mathcal{H}}}

\def\gJ{{\mathcal{J}}}

\def\gL{{\mathcal{L}}}

\def\gO{{\mathcal{O}}}

\def\gQ{{\mathcal{Q}}}

\def\gS{{\mathcal{S}}}

\def\gX{{\mathcal{X}}}

\newcommand{\E}{\mathbb{E}}

\newcommand{\R}{\mathbb{R}}

\newcommand{\KL}{\mathbb{D}_{\mathrm{KL}}}

\DeclareMathOperator*{\argmin}{arg\,min}

\def\vnu{{\bm{\nu}}}

\newcommand{\simplex}[1]{\Delta_{#1}}

\theoremstyle{definition}

\theoremstyle{definition}

\usepackage[acronym]{glossaries}
    \newacronym{hri}{HRI}{human--robot interaction}
    \newacronym{map}{MAP}{maximum a posteriori}

\newacronym[\glslongpluralkey={degrees of freedom}]{dof}{DOF}{degree of freedom}
\newacronym{ot}{OT}{optimal transport}

\newacronym{poe}{PoE}{product of experts}
\newacronym{moe}{MoE}{mixture of experts}

\newacronym{osc}{OSC}{operational space control}
\newacronym[\glslongpluralkey={artificial potential fields}]{apf}{APF}{artificial potential field}
\newacronym[\glslongpluralkey={Riemannian motion policies}]{rmp}{RMP}{Riemannian motion policy}
\newacronym[\glslongpluralkey={geometric dynamic systems}]{gds}{GDS}{geometric Dynamical System}

\newacronym[\glslongpluralkey={energy based models}]{ebm}{EBM}{energy based model}
\newacronym{cbf}{CBF}{control barrier functions}

\newacronym{pbds}{PBDS}{Pullback Bundle Dynamical Systems}
\newacronym{smc}{SMC}{sequential Monte-Carlo}
\newacronym{sis}{SIS}{sequential importance sampling}
\newacronym{emd}{EMD}{entropic mirror descent}

\newacronym{uub}{UUB}{uniformly ultimately bounded}
\newacronym{bibo}{BIBO}{bounded-input, bounded-output}
\newacronym{bibs}{BIBS}{bounded-input, bounded-state}

\newacronym{r2toy}{R2-Toy}{2D point-mass navigation task}
\newacronym{se2toy}{SE2-Toy}{planar pose point-mass navigation task}
\newacronym{se3sort}{SE3-Sort}{7-DoF cube sorting task}
\newacronym{se3stack}{SE3-Stack}{7-DoF cube stacking task}
\newacronym{ustudy}{USER-STUDY}{7-DoF real-robot cube stacking study}

\newacronym{bspin}{B-SPIN}{weighted SPIN}
\newacronym{aspin}{A-SPIN}{argmax SPIN}
\newacronym{spin}{SC-SPIN}{shared-control SPIN}
\newacronym{osa}{O-SA}{observer-based shared autonomy}

\newacronym{bagel}{BAGEL}{Belief-based Arbitration with GEometric poLicy composition}
\newacronym{bagelmap}{BAGEL-MAP}{BAGEL with MAP goal selection}
\newacronym{bagelfixed}{BAGEL-Fixed}{BAGEL with fixed arbitration}
\newacronym{bagelobs}{BAGEL-Obs}{BAGEL with the operator as observation}
\newacronym{teleop}{Teleop}{pure teleoperation}
\newacronym{irmp}{RMP-Inferred}{autonomous RMP with goal inference}
\newacronym{gtrmp}{RMP-Oracle}{autonomous RMP with known goal}

\newacronym{tsr}{TSR}{task success rate}
\newacronym{tct}{TCT}{task completion time}
\newacronym{tcc}{TCC}{task completion cost}
\newacronym{ts}{TSS}{task-space smoothness}
\newacronym{qs}{QS}{joint-space smoothness}
\newacronym{oe}{OE}{operator effort}
\newacronym{al}{AL}{alignment}
\newacronym{oc}{OC}{operator consistency}
\newacronym{nasatlx}{NASA-TLX}{NASA task load index}
\newacronym{cueq}{C-UEQ}{custom user experience questionnaire}

\newacronym{vi}{VI}{variational inference}
\newacronym{elbo}{ELBO}{evidence lower bound}

\usepackage{marginnote}
\usepackage{soul}
\usepackage[font=small]{caption}
\usepackage{hyperref}
\usepackage{svg}
\usepackage[inline]{enumitem}
\newcounter{romanitem}
\SetEnumitemKey{romanitems}{before=\usecounter{romanitem},label=(\roman{romanitem})}
\SetEnumitemKey{romanparagraphs}{romanitems,wide=\parindent,listparindent=\parindent,nosep,font=\itshape}
\SetEnumitemKey{romaninline}{romanitems,mode=unboxed,itemjoin=\space,afterlabel=\space}
\newcommand{\pairedromanitem}{%
  \addtocounter{romanitem}{2}%
  \item[(\romannumeral\numexpr\value{romanitem}-1\relax--\roman{romanitem})]}
\usepackage{xcolor}
\usepackage{siunitx}
\usepackage[noabbrev,sort]{cleveref}
\crefname{figure}{fig.}{figs.}
\Crefname{figure}{Fig.}{Figs.}
\crefname{table}{tab.}{tabs.}
\Crefname{table}{Tab.}{Tabs.}
\crefname{section}{sec.}{secs.}
\Crefname{section}{Sec.}{Secs.}
\crefname{subsection}{sec.}{secs.}
\Crefname{subsection}{Sec.}{Secs.}
\crefname{subsubsection}{sec.}{secs.}
\Crefname{subsubsection}{Sec.}{Secs.}
\crefname{equation}{eq.}{eqs.}
\Crefname{equation}{Eq.}{Eqs.}
\crefname{chapter}{chapter}{chapters}
\Crefname{chapter}{Chapter}{Chapters}
\crefname{algorithm}{alg.}{algs.}
\Crefname{algorithm}{Alg.}{Algs.}
\crefname{part}{part}{parts}
\Crefname{part}{Part}{Parts}
\creflabelformat{equation}{#2#1#3}
\crefrangelabelformat{chapter}{#3#1#4--#5#2#6}
\crefrangeformat{enumi}{#3#1#4--#5#2#6}
\labelcrefmultiformat{enumi}{#2#1#3}{ and~#2#1#3}{, #2#1#3}{, and~#2#1#3}
\crefmultiformat{figure}{figures~#2#1#3}{ and~#2#1#3}{, #2#1#3}{, and~#2#1#3}
\Crefmultiformat{figure}{Figures~#2#1#3}{ and~#2#1#3}{, #2#1#3}{, and~#2#1#3}

\definecolor{palette1}{HTML}{0000FF} 
\definecolor{palette2}{HTML}{FF0090} 
\definecolor{palette3}{HTML}{808080} 
\definecolor{palette4}{HTML}{21ABCD} 
\definecolor{palette5}{HTML}{800080} 

\IEEEaftertitletext{\vspace{-10pt}\begin{minipage}{\textwidth}
\normalfont
\centering
\includegraphics[width=0.95\linewidth]{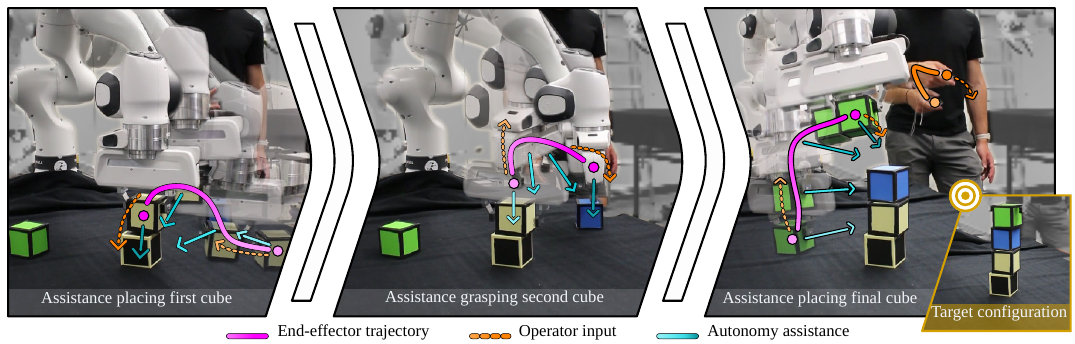}
\captionof{figure}{
Assisted teleoperation during a cube-stacking task from our user study.
The operator must stack the cubes in a specified order unknown to the autonomy, using the black cube as a fixed base.
The operator provides continuous velocity commands as desired twists through a VR controller (orange, dashed).
Our method infers the intended goal and generates autonomous assistance (cyan, solid), while continuously adapting the balance between operator control and assistance.
The resulting end-effector trajectory is shown in magenta (solid).
Lighter to darker colors indicate time progression along all paths and arrows.
}
\label{fig:hero}
\end{minipage}
\vspace{5pt}}

\makeatletter
\newcommand{\mycolor@choose}[2]{%
  \ifcase#1
    \textcolor{black}{#2}
  \or \textcolor{palette1}{#2}%
  \or \textcolor{palette2}{#2}%
  \or \textcolor{palette3}{#2}%
  \or \textcolor{palette4}{#2}%
  \or \textcolor{palette5}{#2}%
  \else \textcolor{black}{#2}
  \fi
}
\newcommand{\mycolor}[2]{\mycolor@choose{#1}{#2}}
\makeatother

\makeatletter
\g@addto@macro\normalsize{%
  \setlength{\abovedisplayskip}{3pt plus 1pt minus 1pt}
  \setlength{\belowdisplayskip}{3pt plus 1pt minus 1pt}
  \setlength{\abovedisplayshortskip}{0pt plus 1pt}
  \setlength{\belowdisplayshortskip}{3pt plus 1pt minus 1pt}
}
\makeatother

\newif\ifanonymous
\anonymousfalse 

\begin{document}
\bstctlcite{IEEEexample:BSTcontrol}

\title{Belief-Based Geometric Policy Composition \\ for Shared Autonomy}

\ifanonymous
\author{
  Anonymous Authors
  \thanks{Supplementary video and additional results: \textcolor{blue}{\href{https://bagel-robotics.github.io}{\nolinkurl{bagel-robotics.github.io}}}}
}
\else
\author{
Kay Pompetzki$^{1}$,
Cristiana de Farias$^{1}$,
Joao Carvalho$^{2}$,
Yaonan Zhu$^{5}$,\\
Yasuhisa Hasegawa$^{6}$,
Georgia Chalvatzaki$^{1,3,4}$,
Jan Peters$^{1-4}$
\thanks{
$^1$Technical University of Darmstadt;
$^2$German Research Center for Artificial Intelligence (DFKI);
$^3$Robotics Institute Germany (RIG);
$^4$Hessian Center for Artificial Intelligence (hessian.AI);
$^5$The University of Tokyo;
$^6$Nagoya University;
Corresponding author: \texttt{kay@robot-learning.de}}
\thanks{Supplementary video and additional results: \textcolor{blue}{\href{https://bagel-robotics.github.io}{\nolinkurl{bagel-robotics.github.io}}}}
\thanks{This work was supported by the German Federal Ministry of Research, Technology and Space (BMFTR) under the Robotics Institute Germany (RIG) and the DEMETER project (Grant no.: 01DR25003), the EU’s Horizon Europe project ARISE (Grant no.: 101135959)}
\thanks{This work has been submitted to the IEEE for possible publication. Copyright may be transferred without notice, after which this version may no longer be accessible.}
}

\makeatletter
\let\st@red@title\@title
\def\@title{%
  \begin{flushleft}
    \vspace{-2.0em}
    {\normalfont\small\textit{Preprint}\par}
    \vspace{-10pt}\noindent\rule{\textwidth}{0.1pt}
  \end{flushleft}
  \vskip0.5em\st@red@title}
\makeatother
\fi



\maketitle

\begin{abstract}
Shared autonomy requires inferring operator intent while balancing autonomous assistance with direct operator control.
Many shared-autonomy approaches rely on goal estimates to select assisting policies or determine control authority, which can lead to conflicting assistance when the operator needs to deviate from the predicted motion.
We propose \acrshort{bagel}, a shared-autonomy framework that combines Bayesian goal inference with belief-weighted geometric policy composition using Riemannian Motion Policies.
Operator input serves both as evidence for goal inference and as a direct control policy, allowing the operator to redirect the robot when autonomous guidance is insufficient.
A separate belief adjusts the relative influence of operator input and autonomous assistance on the robot's motion.
We analyze the resulting composition as a virtual mechanical system, establishing passivity under fixed policy weights and bounding the storage changes induced by belief updates.
Experiments in planar navigation and $SE(3)$ manipulation demonstrate high task success across increasingly complex settings.
In a real-robot study with 18 participants, our method achieves objective performance comparable to fixed arbitration but is significantly preferred over it and receives higher assistance-specific ratings.
Our results show that adapting control authority can improve the operator experience even when task performance is similar.
\end{abstract}



\section{Introduction}
\label{sec:introduction}
Assisted teleoperation, including shared control and shared autonomy, combines human input with autonomous capabilities to improve task performance, satisfy constraints, and reduce the operator's workload.
It is commonly described in terms of intent detection, arbitration, and communication~\cite{losey_2018_sa_survey}.
Arbitration determines the relative influence of the operator and autonomy on the robot's motion, often by combining their respective commands~\cite{selvaggio_2021_sa_survey}.
This relative influence is referred to as control authority.
In shared autonomy, this allocation can adapt online based on information inferred about the operator, task, or environment.
A common approach is to infer the operator's intended goal and adjust assistance based on confidence in that estimate~\cite{dragan_2013_sa,jain_2019_sa,javdani_2018_sa}.
Designing such assistance, in turn, raises two distinct questions: How should operator and autonomous behaviors be composed? How much authority should be assigned to each one?

Both questions depend on the role assigned to the operator's commands in the shared-control loop.
Autonomous assistance is particularly valuable when the operator's task is difficult to execute.
However, because the autonomous system can face uncertainty, the operator can help with external commands.
Some methods let them directly influence the robot motion~\cite{khoramshahi_2019_sa,maeda_2022_sa,gottardi_2022_sc,losey_2022_sa}.
Others primarily use the inputs as evidence to infer the intended autonomous behavior (we use behavior and policy interchangeably)~\cite{javdani_2015_sa,javdani_2018_sa,nikolaidis_2017_sa,allenspach_2024_sa}.
A third line of work combines intent inference with direct operator control through explicit arbitration~\cite{dragan_2013_sa,muelling_2017_sa,jain_2019_sa,ewerton_2020_sc}.
In these works, the operator's input provides evidence about what the autonomous behavior should do while also expressing motion that the autonomy may not have anticipated.
In this work, we seek to preserve the operator as both a source of evidence and a direct contributor to the generated motion.

The operator and the autonomous behaviors may, however, have different objectives and operate in different task geometries.
Linear blending can be applied to combine their actions through scalar weights, implicitly treating them as interchangeable vectors in a common space, but becomes restrictive when behaviors are defined over different task spaces or their relevance varies with direction.
For instance, in a stacking task, such as in \cref{fig:hero},  when the operator steers the robot toward the cube that is next in the stacking order, the assistance may pull away and toward a different placement pose.
The two behaviors then compete along some directions while remaining compatible along others.
A single scalar weight, therefore, cannot independently regulate their contributions across directions.
When autonomous assistance conflicts with the operator's intended motion, the operator may resist the assistance rather than benefit from it~\cite{bowman_2023_sa}.
Moreover, blending individually safe trajectories does not necessarily produce a safe trajectory~\cite{trautman_2015_probabilistic_sa}.
Probabilistic formulations that resolve such disagreement rather than averaging it have been reported to produce fewer collisions than linear blending~\cite{ezeh_2017_probabilistic}.
Another approach to combining behaviors beyond linear blending is to use geometric policy representations, in which each behavior is associated with a metric that determines its contribution to the resulting motion~\cite{ratliff_2018_rmp,cheng_2021_rmpflow}.
In shared control, these representations have been used to structure assistance beyond scalar action blending~\cite{oh_2020_natural_sa,oh_2023_sc}.
Particularly, belief-weighted \acrfullpl{rmp} further allow goal-directed assistance to be composed under uncertain intent~\cite{allenspach_2024_sa}.
In this formulation, however, the operator's input enters as an observation rather than as a policy within the composition.

Even if we include the operator's input as a policy within the geometric composition, the question remains how much authority autonomous assistance should receive.
In particular, confidence in the inferred goal alone does not establish whether such assistance is appropriate.
Under model misspecification, the posterior over candidate goals can become concentrated even when none of them adequately explains the operator's behavior~\cite{zurek_2021_situational_sa}, leaving the operator constrained toward a likely but incorrect goal~\cite{losey_2022_sa}.
This distinction also matters to operators.
Studies report that operators miss the ability to override autonomous motion~\cite{balachandran_2020_adaptive_sa}, and prefer systems that yield to direct teleoperation~\cite{manschitz_2025_sampling,maeda_2022_sa}.
Prior work has addressed related aspects of \gls{hri} by modeling additional latent properties, such as the operator's willingness to adapt to the robot's assistance~\cite{nikolaidis_2017_sa}, or by using agreement between operator and autonomy to regulate assistance~\cite{gopinath_2017_sa,song_2024_sa}.
These observations motivate treating authority as an uncertain quantity in its own right, informed by the interaction between operator and autonomy rather than determined solely from confidence in the inferred goal.

In this work, we address both policy composition and authority allocation with \gls{bagel}, a belief-dependent geometric policy composition for shared autonomy.
The operator enters the task geometry directly as a velocity-tracking policy, while a recursively inferred belief over candidate goals determines the relative weighting of goal-directed autonomous policies.
A second belief over a binary authority variable determines their total weight relative to the operator.
Goal confidence biases the predicted authority, while agreement between the belief-weighted autonomous assistance and the operator provides evidence to correct this prediction.
The operator and autonomous behaviors are then combined in a single geometric composition using these hierarchical weights.
Both beliefs are regularized using relative entropy to limit abrupt changes over time.
We analyze how these belief-dependent changes affect the virtual energy of the composition.
\gls{bagel} uses \glspl{rmp} as geometric policies, although the framework is not limited to this representation.

Across increasing task complexity, \gls{bagel} maintains full task success where methods without direct operator control or adaptive arbitration fail.
In a real-robot study with \num{18} participants, \gls{bagel} achieves objective performance comparable to fixed arbitration but is significantly preferred.
The main contributions of this work are:
\begin{itemize}[romaninline]
\item \gls{bagel}, a geometric shared-autonomy formulation that embeds the operator directly into the task geometry while using their commands as evidence to infer and compose goal-directed autonomous behaviors;
\item an arbitration mechanism that treats autonomous authority as a separate latent variable with its own dynamics and observation model, rather than determining authority directly from confidence in the inferred goal;
\item an analysis of belief-dependent policy composition that treats the operator as an external energy port and separately bounds storage changes induced by goal and authority belief updates;
and \item an experimental evaluation across planar navigation and SE(3) manipulation, including comparisons of operator-input roles, goal inference, and arbitration, and a real-robot study with \num{18} participants.
\end{itemize}

\section{Related Work}
\label{sec:related_work}

We review prior work on the role of operator input, the composition of operator and autonomous behaviors, and how their relative influence on robot motion is determined.

\subsection{Operator Input in Shared Autonomy}
\label{sec:related:operator_role}
Shared-autonomy formulations differ in how operator input is used alongside autonomous assistance~\cite{losey_2018_sa_survey,selvaggio_2021_sa_survey}.
One way to combine the policy and operator is to treat the operator's input as an observation.
Formulations based on partially observable Markov decision processes infer a belief over the operator's goal from their input and act on it~\cite{javdani_2015_sa,javdani_2018_sa,nikolaidis_2017_sa}.
The same structure has been used to weight geometric policies~\cite{allenspach_2024_sa}.
Here, the operator's input updates the weights of goal attractors without entering the composition.
The operator therefore influences motion through the inferred belief rather than directly through the command.

Alternatively, operator input can directly influence robot motion.
A task hierarchy, for instance, can restrict the operator's input to the null space of an autonomous objective~\cite{abi_2016_haptic,selvaggio_2019_sc}.
In this manner, the system preserves operator control without interfering with the higher-priority task.
Operator input can also be reshaped rather than restricted through a task hierarchy.
In such cases, the operator's input is transformed according to the curvature of an approximated value function~\cite{oh_2023_sc} or the Fisher information of the robot's policy~\cite{oh_2020_natural_sa}. 
The input can also be denoised toward a learned expert distribution~\cite{yoneda_2023_sa_il_diffusion,sun_2025_sc_il_consistency}.
Lastly, the operator's input can be combined with autonomous actions.
This can be done through a convex combination~\cite{dragan_2013_sa,muelling_2017_sa,jain_2019_sa,qiao_2021_sc,gopinath_2017_sa,song_2024_sa}, additive contributions~\cite{schaff_2020_sa_residual_rl,maeda_2022_sa,khoramshahi_2019_sa,gottardi_2022_sc}, or probabilistic composition~\cite{trautman_2015_probabilistic_sa,ezeh_2017_probabilistic,ewerton_2020_sc,wang_2025_inference,jiang_2026_sa}.
Some of these approaches also infer the operator's intent, allowing the operator to influence both the autonomous assistance and the resulting action.

\gls{bagel} falls into the category where the operator's input is combined with autonomous actions, thus representing the operator as a policy within the same geometric composition as the autonomous behaviors.

\subsection{Composing Operator and Autonomous Behaviors}
\label{sec:related:composition}
Shared autonomy requires combining operator input and autonomous assistance.
A common approach is linear action blending, where operator and autonomous commands are combined using a scalar arbitration weight~\cite{selvaggio_2021_sa_survey}.
Alternatively, desired behaviors can be expressed as objectives or constraints.
Weighted inverse kinematics combines tracking objectives with geometric and kinematic constraints~\cite{rakita_2018_relaxedik,rakita_2021_collisionik,wang_2023_rangedik}.
Other methods sample candidate configurations against predicted constraint costs~\cite{manschitz_2025_sampling} or incorporate arbitration into a receding-horizon optimization problem~\cite{broad_2019_mpc_sa,jabbour_2026_mpc_sa}.
Safety constraints can be enforced through quadratic programming~\cite{uzun_2025_sa_cbf} or through inverse kinematics and projection after action blending~\cite{zhu_2023_shared,guler_2026_sa_cbf}.
Virtual fixtures similarly guide teleoperation toward desired trajectories or away from restricted regions~\cite{bowyer_2014_virtual_fixtures,raiola_2018_co,abi_2020_haptic}.

Operator and autonomous behaviors can also be combined probabilistically.
Probabilistic shared control combines operator and autonomous predictions through a joint distribution~\cite{trautman_2015_probabilistic_sa,ezeh_2017_probabilistic}.
Belief-weighted value functions combine candidate goals under intent uncertainty~\cite{javdani_2015_sa,javdani_2018_sa,nikolaidis_2017_sa}.
Learned generative models have also been used to guide teleoperated motion~\cite{tanwani_2017_sa,ewerton_2020_sc}.
Energy-based formulations combine policies or objectives through products of experts~\cite{urain_2023_cep}.
Related product-based formulations steer generative policies using operator input~\cite{wang_2025_inference} or fuse operator and autonomous policies based on the estimated uncertainty of the autonomous policy~\cite{jiang_2026_sa}.

Geometric formulations instead compose dynamical policies.
\gls{apf} and \gls{osc} provide foundational approaches to robot motion control~\cite{khatib_1986_apf,khatib_1987_osc,nakanishi_2008_osc}.
Later frameworks compose dynamical policies on non-Euclidean manifolds~\cite{ratliff_2018_rmp,cheng_2021_rmpflow,bylard_2021_pbds}.
Geometric fabrics further develop geometric motion design using Finsler geometry~\cite{ratliff_2021_gf,van_2022_gf}.
In these frameworks, metrics govern the directional influence of individual policies during composition.
Additive potential-field composition can be recovered with isotropic metrics and suitable potential terms~\cite{gottardi_2022_sc,jain_2019_sa,song_2024_sa}, while strongly weighted metrics can approximate prioritized task hierarchies~\cite{antonelli_2009_stability,flacco_2015_teleop}.
Convex combinations of dynamical systems weighted by task beliefs arise in the same way~\cite{khoramshahi_2019_sa,jeon_2020_sa,losey_2022_sa}.
Motion policies and their relative weights have been learned from demonstrations~\cite{mukadam_2020_rmpfusion,rana_2020_rmpflow}, while online methods select compositions by evaluating short rollouts~\cite{hansel_2023_hipbi,le_2023_hipot}.
In shared control, geometric formulations have been used to reshape operator commands~\cite{oh_2023_sc,oh_2020_natural_sa} or compose autonomous policies according to inferred intent~\cite{allenspach_2024_sa}.

In \gls{bagel}, a belief over candidate goals weights the autonomous goal policies, while a separate belief regulates how much the resulting assistance influences the robot's motion relative to the operator.
The resulting metrics determine the direction-dependent contributions of the operator and autonomous behaviors.

\subsection{Arbitrating Authority under Intent Uncertainty}
\label{sec:related:arbitration}
Composing operator and autonomous behaviors requires deciding how much each should influence the robot's motion.
We refer to this relative influence as control authority.
A common approach derives the arbitration weight from confidence in the inferred goal~\cite{dragan_2013_sa,muelling_2017_sa,qiao_2021_sc}.
This confidence can be estimated from the history of operator inputs or through recursive Bayesian filtering~\cite{jain_2019_sa}.
Other formulations use the inferred goal belief to weight autonomous behaviors~\cite{gottardi_2022_sc}, or act on belief-weighted value functions without an explicit arbitration weight~\cite{javdani_2015_sa,javdani_2018_sa}.
However, a confident goal estimate does not necessarily imply that the assistance is appropriate.
The posterior may concentrate on a goal even when none of the candidates explains the operator's input~\cite{zurek_2021_situational_sa}.

Other approaches adjust authority based on disagreement between the operator's commands and autonomous assistance~\cite{song_2024_sa,gopinath_2017_sa}.
Uncertainty about the target or the autonomy's ability to complete the task can also reduce autonomous authority~\cite{owan_2015_sa,li_2020_sa,balachandran_2020_adaptive_sa}.
The variance of learned motion distributions can likewise determine the strength of autonomous assistance~\cite{tanwani_2017_sa,ewerton_2020_sc}, while other formulations account for uncertainty in the autonomous policy~\cite{guleccyuz_2025_sc,jiang_2026_sa}.
Arbitration rules can also be learned from operator input and candidate autonomous actions~\cite{oh_2021_learning_arbitration}.
Authority may be allocated separately across command dimensions instead of using a single weight~\cite{bowman_2023_sa}.
The operator's influence can also be determined by the control formulation itself.
For example, operator input can be restricted to the null space of higher-priority objectives~\cite{abi_2016_haptic,selvaggio_2019_sc} or incorporated as an external force~\cite{khoramshahi_2019_sa,maeda_2022_sa}.
Minimal-intervention methods preserve the operator's command unless assistance is necessary~\cite{reddy_2018_sa_deep_rl,broad_2019_mpc_sa}.
Some methods also adapt control authority while preserving passivity~\cite{balachandran_2020_adaptive_sa,balachandran_2023_passive_sa,guleccyuz_2025_sc}.
Finally, authority can depend on inferred properties of the operator, such as their willingness to adapt~\cite{nikolaidis_2017_sa} or their skill level~\cite{atan_2025_sa}.
In these formulations, authority is typically determined or constrained rather than explicitly modeled as a separate belief.

In \gls{bagel}, authority is represented by a separate latent variable whose belief is updated recursively.
The update uses both goal confidence and agreement between the operator's command and the belief-weighted autonomous assistance.
The belief can therefore shift toward operator control when assistance disagrees with the operator, even if the inferred goal is highly confident.
	

\section{Preliminaries}
\label{sec:preliminaries}
We briefly review the \gls{gds} formulation and its product-of-experts interpretation, followed by variational inference and entropy-regularized optimization.

\subsection{Composing Local Policies}
Geometric formulations compose local policies, each encoding a specific behavior, e.g., goal reaching, obstacle avoidance, or damping on its own task manifold~\cite{ratliff_2018_rmp,li_2021_rmp2,cheng_2021_rmpflow}.

\subsubsection{Geometric dynamical systems}
A \gls{gds}~\cite{cheng_2021_rmpflow,li_2021_rmp2} on a task manifold $\gX$ is a second-order system
\begin{align*}
    {}^{\gX}\mM(\vx,\dot{\vx})\,\ddot{\vx} + {}^{\gX}\vxi_{\mathrm{G}}(\vx,\dot{\vx})
    = -\nabla_{\vx}{}^{\gX}\Phi(\vx) - {}^{\gX}\mB(\vx,\dot{\vx})\,\dot{\vx},
\end{align*}
with a state-dependent metric ${{}^{\gX}\mM\succeq\vzero}$, potential $\Phi$, damping ${{}^{\gX}\mB\succeq\vzero}$, and the curvature term $\vxi_{\mathrm{G}}$, which vanishes for constant metrics.
Collecting all forces into ${{}^{\gX}\vf = -\nabla_{\vx}{}^{\gX}\Phi - {}^{\gX}\mB\,\dot{\vx} - {}^{\gX}\vxi_{\mathrm{G}}}$, a policy leaf is represented by a pair ${\pi=({}^{\gX}\vf,{}^{\gX}\mM)}$.

\subsubsection{Composition}
\label{sec:preliminaries:composition}
Let ${\phi:\gQ\to\gX}$ be a smooth task map from the configuration space ${\gQ\subseteq\R^{d}}$, where $d$ denotes the system's \glspl{dof}, with Jacobian
${\mJ=\partial\phi/\partial\vq}$.
The \emph{pushforward} maps velocities as ${\dot{\vx}=\mJ\dot{\vq}}$, and the \emph{pullback} returns the metric and force to $\gQ$,
${{}^{\gQ}\mM = \mJ^{\intercal}{}^{\gX}\mM\,\mJ}$ and 
${{}^{\gQ}\vf = \mJ^{\intercal}\big({}^{\gX}\vf - {}^{\gX}\mM\,\dot{\mJ}\dot{\vq}\big)}$.
Leaves are arranged in a tree whose root is $\gQ$.
Pulling all leaves back and resolving them gives the configuration-space acceleration
${\ddot{\vq} = \left(\textstyle\sum_i {}^{\gQ}\mM_i\right)^{\!\dagger} \textstyle\sum_i {}^{\gQ}\vf_i}$,
a metric-weighted average in which each leaf contributes in proportion to its metric.
For pulled-back leaves ${\pi_i=({}^{\gQ}\vf_i,{}^{\gQ}\mM_i)}$, we write their weighted sum as
${\sum_i w_i\pi_i=\big(\sum_i w_i\,{}^{\gQ}\vf_i,\,\sum_i w_i\,{}^{\gQ}\mM_i\big)}$~\cite{ratliff_2018_rmp}.
Under structural conditions on the leaf metrics and damping, the composed system at the root is again a \gls{gds} with corresponding stability guarantees~\cite{cheng_2021_rmpflow}.
RMPfusion~\cite{mukadam_2020_rmpfusion} extends this framework to state-dependent policy weights. 
As changing these weights also changes the underlying Lyapunov function, its pullback includes an additional correction term to preserve stability.

\subsection{Geometric Planning as a Product of Experts}
\label{sec:preliminaries:poe}
The composition of local policies in \cref{sec:preliminaries:composition} can be formulated as a least-squares problem.
Let ${\va=\ddot{\vq}\in\gA}$ denote the action and $\vs_t$ the state and contextual information available at time $t$.
Locally at the current state, 
\begin{align}
    \label{eq:preliminaries:least_squares}
    \begin{aligned}
    \va^{\star}_t
    &= \textstyle\argmin_{\va\in\gA}\;\sum_i w_i\,\gJ_{i}(\vs_t,\va)\\
    &= \textstyle\argmin_{\va\in\gA}\;\sum_i w_i
       \big(\va-{}^{\gQ}\va_i\big)^{\!\intercal}{}^{\gQ}\mM_i
       \big(\va-{}^{\gQ}\va_i\big),
    \end{aligned}
\end{align}
where ${\gJ_{i}(\vs_t,\va)}$ is a quadratic cost associated with a local policy $i$, 
${{}^{\gQ}\va_i={}^{\gQ}\mM_i^{\dagger}\,{}^{\gQ}\vf_i}$ is its desired acceleration,
and ${{}^{\gQ}\mM_i\succeq\vzero}$ represents its metric.
Both depend on $\vs_t$.
For clarity, we omit all dependencies on joint states, task maps, and task-space representations.
Additional weights ${w_i\in\R_{+}}$ can be used to trade the local policies against each other.
In this work, belief-dependent weights are used for goal-directed policy composition and authority arbitration.
Composing multiple objectives can equivalently be viewed probabilistically using \glspl{ebm}~\cite{toussaint_2010_bayesian_osc, hansel_2023_hipbi, le_2023_hipot, urain_2023_cep}.
Each term of \cref{eq:preliminaries:least_squares} becomes a Gibbs distribution, and their composition a \gls{poe},
${q^{\pi}(\va\mid\vs_t) \propto \textstyle\prod_{i}\exp\!\big(-\gJ_{i}(\vs_t,\va)\big)^{w_i}}$.
Since each factor is Gaussian in $\va$, the \gls{map} estimate recovers the policy composition in \cref{sec:preliminaries:composition}, with each leaf scaled by its weight $w_i$.

\subsection{Variational Inference}
\label{sec:preliminaries:vi}
When a policy depends on an uncertain latent variable $\vz$, the \gls{map} estimate requires marginalizing over $\vz$,
    ${q^{\pi}(\va\mid\vs_t) = \textstyle\sum_{\vz} p(\va,\vz\mid\vs_t)}$.
Hence, the  solution loses its closed form
as the logarithm of the resulting sum no longer decomposes.
Variational inference uses a distribution $b(\vz)$ to get a tractable lower bound~\cite{beal_2003_vi, blei_2017_vi}.
By Jensen's inequality,
\begin{align*}
    \log \textstyle\sum_{\vz}
    p(\va,\vz\mid\vs_t)
    \;\ge&\;
    \E_{\vz\sim b}\big[\log p(\va\mid\vs_t,\vz)\big]\\
    &\qquad
    - \KL\big(b(\vz)\,\|\,p(\vz\mid\vs_t)\big). \nonumber
\end{align*}
The bound is tight when $b(\cdot)$ equals the posterior $p(\vz\mid\va,\vs_t)$.

\subsection{Entropy-Regularized Optimization}
\label{sec:preliminaries:emd}
To regularize belief updates over the latent goal and autonomous authority, we use relative entropy.
Let $b_{\mathrm{old}}(\vz)$ denote the previous belief and $p(\vz)$ a target distribution.
Using the KL divergence as the Bregman divergence, we constrain the update toward $p$ to remain close to $b_{\mathrm{old}}$,
\begin{align*}
    \textstyle\argmin_{b}\;\KL\big(b\,\|\,p\big)
    \quad\text{s.t.}\quad
    \KL\big(b\,\|\,b_{\mathrm{old}}\big)\le\epsilon,
\end{align*}
where ${\epsilon\in\R_{+}}$ bounds the change in the belief.
The solution corresponds to the entropic mirror-descent update ${b^{\star}(\cdot)\;\propto\;b_{\mathrm{old}}(\cdot)^{1-\eta}\,p(\cdot)^{\eta}}$, with step size ${\eta\in(0,1]}$ controlling the strength of the update~\cite{beck_2003_emd, peters_2010_reps}.
At ${\eta=1}$, the update recovers $p$, while smaller values keep it closer to $b_{\mathrm{old}}$.
	

\section{Belief-Based Policy Composition for Geometry-Aware Shared Autonomy}
\label{sec:method}
\begin{figure*}[t]
  \centering
  \includegraphics[width=0.95\linewidth]{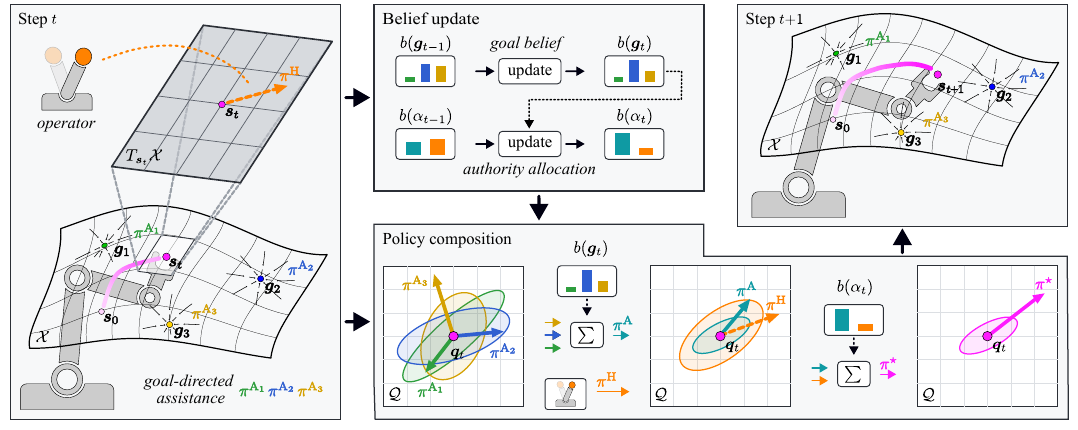}
  \caption{
    We show an overview of a \gls{bagel} planning step.
    At \textbf{step $\bm{t}$ (left)}, the robot is at state $\vs_t$ on the task manifold $\gX$, where goal-directed policies $\pi^{\mathrm{A}_n}$ attract it toward candidate goals $\vg_n$. 
    The operator commands a motion $\pi^{\mathrm{H}}$ in the tangent space $\mathrm{T}_{\vs_t}\gX$. 
    During the \textbf{belief update (top)} the goal belief $b(\vg_t)$ and, conditioned on it, the authority belief $b(\alpha_t)$ are updated.
    Then we perform \textbf{policy composition (bottom)}. 
    In the configuration space $\gQ$, the goal policies are weighted by $b(\vg_t)$ and combined into $\pi^{\mathrm{A}}$. 
    The authority belief $b(\alpha_t)$ then arbitrates between $\pi^{\mathrm{A}}$ and $\pi^{\mathrm{H}}$ to obtain $\pi^{\star}$ (ellipses: metrics, arrows: forces).
    Finally, at \textbf{step $\bm{t{+}1}$ (right)} the robot moves to $\vs_{t+1}$ and the cycle repeats.
    }

  \label{fig:method:overview}
\end{figure*}

We formulate shared autonomy as adaptive policy composition under uncertain human intent.
Our approach, \acrfull{bagel}, incorporates operator input directly into geometric policy composition (\cref{sec:method:operator_leaf}).
A belief over candidate goals weights goal-directed autonomous behaviors (\cref{sec:method:goal_blending}).
This belief is updated recursively, using entropic regularization to limit abrupt changes.
A second, similarly regularized belief governs the relative influence of operator input and autonomous assistance (\cref{sec:method:arbitration}).
\Cref{fig:method:overview} illustrates one control timestep, and \cref{alg:method:bagel} summarizes its computation.

\subsection{Embedding the Operator in the Task Geometry}
\label{sec:method:operator_leaf}
A \gls{gds} (\cref{sec:preliminaries:composition}) is a second-order time-invariant motion generator that depends only on the current state~\cite{cheng_2021_rmpflow,li_2021_rmp2}.
Its behavior results from the geometric, tree-structured composition of multiple policy leaves. 
Each leaf is a \gls{gds} and represents a behavior on its own task manifold.
To achieve geometrically consistent policy blending for assisted teleoperation, we add the operator as an extra leaf of this tree.

Let $\gH$ denote the operator's task manifold, related to the configuration space by a smooth map ${\phi^{\mathrm{H}}:\gQ\to\gH}$.
We represent the operator's desired motion command as a tangent vector ${{}^{\gH}\dot{\vx}^{\mathrm{H}}\in T_{\vx}\gH}$ at the robot's current end-effector pose ${}^{\gH}\vx$.
Thus, the velocity error ${{}^{\gH}\ve = {}^{\gH}\dot{\vx} - {}^{\gH}\dot{\vx}^{\mathrm{H}}}$ with ${{}^{\gH}\dot{\vx} = \mJ^{\mathrm{H}}\,{}^{\gQ}\dot{\vq}}$ is well defined.
In our experiments, $\gH$ is $\R^{2}$, $\mathrm{SE}(2)$ or $\mathrm{SE}(3)$.

Here, the operator commands a direction of motion rather than a configuration to reach.
Unlike the goal-attracting leaves~\cite{ratliff_2018_rmp,cheng_2021_rmpflow,li_2021_rmp2}, the operator leaf therefore carries no potential term.
It acts only on the velocity error.
We define the operator policy leaf ${{}^{\gH}\pi^{\mathrm{H}}=({}^{\gH}\vf^{\mathrm{H}}, {}^{\gH}\mM^{\mathrm{H}})}$ with force
${{}^{\gH}\vf^{\mathrm{H}} = -\,{}^{\gH}\mM^{\mathrm{H}}\,\nabla_{\ve}\Psi^{\mathrm{H}}(\ve)}$ and metric 
${{}^{\gH}\mM^{\mathrm{H}} = \big(m_0 + c\,\|\ve\|\big)\mI}$.
The function $\Psi^{\mathrm{H}}$ is a Rayleigh dissipation function, i.e., a potential on velocity whose gradient gives the damping force~\cite{van_2014_port}.
We choose
    ${\Psi^{\mathrm{H}}(\ve) = k\big(\|\ve\| - \varepsilon \log\big(1 + \varepsilon^{-1}\|\ve\|\big)\big)}$ and
    ${\nabla_{\ve}\Psi^{\mathrm{H}}(\ve) = (\|\ve\| + \varepsilon)^{-1}k\,\ve}$,
with ${k,\varepsilon,m_0,c\in\R^{+}}$.

The function $\Psi^{\mathrm{H}}$ is strictly convex, with ${\Psi^{\mathrm{H}}(\vzero)=0}$ and ${\nabla\Psi^{\mathrm{H}}(\vzero)=\vzero}$.
For small velocity errors, its gradient is approximately linear in $\ve$, while for large disagreement its magnitude approaches $k$.
At the same time, the metric grows with $\|\ve\|$.
Against leaves with constant metrics, the operator leaf gains influence at a rate set by $c$ as the robot's motion deviates from the operator's desired motion.
When the two motions agree, the metric reduces to the constant inertia $m_0$.
In this way the operator's influence is encoded directly in the task geometry, before any explicit arbitration is applied.

\subsection{Blending Goal-Directed Behaviors under Uncertainty}
\label{sec:method:goal_blending}
As introduced in \cref{sec:preliminaries:poe}, the deterministic policy corresponds to the \gls{map} estimate of a \gls{poe},
\begin{align*}
    \va^{\star}_t = \textstyle\argmin_{\va\in\gA} - \log q^{\pi}(\va\mid\vs_t, \vg),
\end{align*}
conditioned on the state ${\vs_t\in\gS}$ and desired goal ${\vg\in\gG\subset\gS}$.
For simplicity, we assume the operator's desired action $\va^{\mathrm{H}}_t$ is part of $\vs_t$.
Since the \gls{gds} objective is quadratic in the action, this \gls{map} estimate admits a closed-form solution.

Following~\cite{urain_2023_cep, hansel_2023_hipbi, le_2023_hipot, allenspach_2024_sa}, we construct the composite policy distribution as a product of experts,
\begin{align*}
    q^{\pi}(\va\mid\vs_t, \vg) \propto q^{\pi}_{\mathrm{G}}(\va\mid\vs_t)q^{\pi}_{\mathrm{H}}(\va\mid\vs_t)q^{\pi}_{\mathrm{A}}(\va\mid\vs_t, \vg).
\end{align*}
Each expert encodes a preference over the robot's action, and their product combines these preferences into a single distribution.
The first term $q^{\pi}_{\mathrm{G}}(\cdot)$ combines the policy leaves that encode geometric constraints, such as obstacle avoidance and joint limits.
The second term $q^{\pi}_{\mathrm{H}}(\cdot)$ is the velocity-tracking leaf from \cref{sec:method:operator_leaf}.
The third $q^{\pi}_{\mathrm{A}}(\cdot)$ represents the attracting behavior of goal-directed \glspl{gds}.
Only $q^{\pi}_{\mathrm{A}}(\cdot)$ depends on the goal location $\vg$.
Prior work on \gls{gds}~\cite{cheng_2021_rmpflow, bylard_2021_pbds,mukadam_2020_rmpfusion} mostly considers the deterministic composition of complementary behaviors, which can typically be satisfied simultaneously.
In shared autonomy, however, goal attractors may represent competing intentions.
Combining them can therefore produce a motion that does not correspond to any intended goal.
The operator's input can be used to infer the intended goal and resolve this ambiguity~\cite{dragan_2013_sa,javdani_2018_sa,jain_2019_sa,allenspach_2024_sa}.
We treat the goal as a latent variable on a finite set $\gG$ of $N$ candidate locations and marginalize it.
Let ${\gO_t\in\{0, 1\}}$ denote a binary task-optimality variable at time $t$.
The resulting policy conditions on the observation history rather than on a particular goal,
\begin{align}
    \label{eq:method:marginal_policy}
    \begin{aligned}
        q^{\pi}(\va\mid\vs_t) \propto&\,q^{\pi}_{\mathrm{GH}}(\va\mid\vs_t) \\
        &\,\textstyle\sum_{\vg\in\gG} q^{\pi}_{\mathrm{A}}(\va\mid\vs_t, \vg)\, p(\vg\mid\vs_{:t},\gO_{:t}), 
    \end{aligned}
\end{align}
where $q^{\pi}_{\mathrm{GH}}(\cdot)$ combines the goal-independent factors $q^{\pi}_{\mathrm{G}}(\cdot)$ and $q^{\pi}_{\mathrm{H}}(\cdot)$.
The posterior $p(\vg\mid\vs_{:t},\gO_{:t})$ is the distribution over the intended goal given all observations up to time $t$.
We maintain a belief $b(\vg)$ over the goal set $\gG$ that approximates it and is updated recursively as new observations arrive.
The belief allows all goal-directed policies to contribute to the motion, rather than committing to the most likely one~\cite{maeda_2022_sa,qiao_2021_sc}.

\Cref{eq:method:marginal_policy} has generally no closed-form solution.
Hence, we approximate it with variational inference, where the belief $b(\cdot)$ is the variational distribution, yielding the \gls{elbo} (see \cref{sec:preliminaries:vi}), 
\begin{align*}
    \log q^{\pi}(\va\mid\vs_t) \ge&\,\log q^{\pi}_{\mathrm{GH}}(\va\mid\vs_t) + \E_{b(\vg)}\left[\log q^{\pi}_{\mathrm{A}}(\va\mid\vs_t, \vg)\right] \nonumber\\
    &\, - \KL\left(b(\vg)\,\|\,p(\vg\mid\vs_{:t},\gO_{:t})\right),
\end{align*}
a tractable surrogate.
For fixed $b(\cdot)$, the bound remains quadratic in $\va$, and maximizing it restores a closed-form solution.
For the discrete set of candidate goals, the belief is a weighted sum of Dirac distributions ${b(\vg) = \sum_{n} \omega_n \delta(\vg - \vg_n)}$, where the belief weights ${\vomega=[\omega_1,\ldots,\omega_N]^\intercal}$ lie on the probability simplex.
The resulting optimal action is the metric-weighted average
\begin{align}
    \label{eq:method:weighted_resolve}
    \va^{\star} =
    \left(\textstyle\sum_{i}\mM_i + \sum_{n}\omega_n\mM_n\right)^{\!-1}
    \left(\textstyle\sum_{i}\vf_i + \sum_{n}\omega_n\vf_n\right),
\end{align}
where $i$ indexes the goal-independent leaves from $q_{\mathrm{GH}}^{\pi}$ and $n$ the goal-directed ones $q_{\mathrm{A}}^{\pi}$.
Thus, the weighting of the goal-directed behaviors follows directly from the variational objective rather than being chosen separately.

We obtain $b(\cdot)$ through recursive Bayesian inference over the intended goal.
To approximate the posterior in \cref{eq:method:marginal_policy}, we follow the control-as-inference view~\cite{toussaint_2010_bayesian_osc, botvinick_2012_planning_as_inference, rawlik_2012_control_as_inference, levine_2018_rl_as_inference}.
Task optimality captures the assumption that the operator's action is more likely under the intended goal than under other goals.
We encode this assumption through the Gibbs likelihood
\begin{align}
    \label{eq:method:gibbs_likelihood_goal}
    p(\gO_t = 1 \mid \vs_t, \vg_t) \propto
    \exp\!\big(-\gJ_{\mathrm{A}}(\vs_t, \vg_t)\big),
\end{align}
with a task-specific objective $\gJ_{\mathrm{A}}(\cdot)$.
For brevity, we omit ${\gO_t=1}$ in what follows.
To let the goal change over time, we model it as a sequence rather than a single parameter.
Conditioning on the observed state sequence, we factorize the inference model as
\begin{align*}
    p(\vg_{:T}, \gO_{:T}\mid\vs_{:T}) \propto&\;
    \textstyle p(\vg_0)p(\gO_0\mid\vs_0,\vg_0)
    \\
    &\,\textstyle\prod_{t=1}^{T}
    p(\gO_t\mid\vs_t,\vg_t)\,
    p(\vg_t\mid\vg_{t-1}). \nonumber
\end{align*}
The transition model ${p(\vg_t\mid\vg_{t-1})}$ leads to a recursive filtering scheme similar to~\cite{jain_2019_sa, balachandran_2020_adaptive_sa}.
Under the Markov property, the filtering posterior follows as
\begin{align}
    \label{eq:method:filter}
    &p(\vg_t\mid\vs_{:t},\gO_{:t}) 
    \approx p(\gO_t\mid\vs_t,\vg_t)\hat{b}_t(\vg_t),
\end{align}
with ${\hat{b}_t(\vg_t)=\sum_{\vg_{t-1}\in\gG} p(\vg_t\mid\vg_{t-1})\,b_{t-1}(\vg_{t-1})}$.
Here, $\hat{b}_t(\cdot)$ propagates the previous belief ${b_{t-1}(\cdot)}$ through the transition model, while the likelihood $p(\gO_t\mid\vs_t,\vg_t)$ incorporates the current observation.
Adopting the resulting posterior directly as the belief, however, can produce large changes between consecutive timesteps. 
These changes alter the weighting of the goal-directed policies in \cref{eq:method:weighted_resolve}, which can lead to abrupt or oscillatory motion~\cite{mukadam_2020_rmpfusion,abu_2020_variable_impedance_control}. 
We therefore regularize the belief update relative to the previous timestep using the entropy-regularized optimization introduced in \cref{sec:preliminaries:emd},
\begin{align*}
    b^{\star}_t = \textstyle\argmin_{b(\cdot)\in\simplex{N}}\;
    &\KL\!\big(b(\vg_t)\,\|\,p(\vg_t\mid\vs_{:t},\gO_{:t})\big)
    \\
    \text{s.t.}\quad
    &\KL\!\big(b(\vg_t)\,\|\,b_{t-1}(\vg_t)\big)\le\epsilon_b. \nonumber
\end{align*}
where ${\epsilon_b\in\R_+}$ bounds the change in the goal belief.
Its solution is available in closed form,
\begin{align}
    \label{eq:method:belief_update}
    b_t(\vg)\,\propto\,b_{t-1}(\vg)^{1-\eta^{\vg}}\,\hat{b}_t(\vg)^{\eta^{\vg}}\,p(\gO_t\mid\vs_t,\vg)^{\eta^{\vg}},
\end{align}
where ${\eta^{\vg}\in(0,1]}$ controls how strongly the belief incorporates the prediction and current evidence.

\subsubsection{Transition model}
Similar to~\cite{jain_2019_sa, ewerton_2020_sc},  we use a $\kappa$-transition kernel over the goal set,
\begin{align*}
    p(\vg_t\mid\vg_{t-1}) =
    \begin{cases}
        1-\kappa, & \vg_t=\vg_{t-1}\\
        \tfrac{\kappa}{N-1}, & \text{otherwise,}
    \end{cases}
    \qquad \kappa\in[0,1].
\end{align*}
The prediction step in \cref{eq:method:filter} becomes a linear map on the goal weights,
\begin{align}
    \label{eq:method:goal_transition}
    \hat{\vomega}_t = \mT^{\vg^\intercal}\vomega_{t-1},
    \quad
    \mT^{\vg} = (1-\kappa)\mI + \tfrac{\kappa}{N-1}\big(\vone\vone^\intercal-\mI\big).
\end{align}
At ${\kappa=0}$, the kernel recovers the assumption of a fixed goal throughout execution.
For ${\kappa=(N-1)/N}$, the kernel gives a uniform prediction independent of the previous goal.
Intermediate values allow the intended goal to change without explicitly modeling how these changes occur.
When ${0<\kappa<1}$, each prediction assigns nonzero probability to every goal.
This prevents hypotheses from being permanently eliminated. 
Such recursive filtering can improve inference when the user's goal changes during execution. 
This flexibility, however, can reduce performance when the goal remains fixed~\cite{jain_2019_sa}.
Thus, the transition kernel allows the belief to adapt to changes in intent, while the relative-entropy constraint limits the magnitude of each belief update.

\subsubsection{Likelihood}
The likelihood in \cref{eq:method:gibbs_likelihood_goal} measures how well each goal-directed policy agrees with the operator's intended motion.
While the operator provides input, goals inducing a similar motion are considered more likely.
When no input is given, we assume the autonomous motion is consistent with the operator's intent and favor goals that require little correction. Here, each $n$-th goal induces an acceleration $\ddot{\vq}^{\mathrm{A}_n}$ in configuration space.
A single Euler step gives the corresponding velocity $\dot{\vq}^{\mathrm{A}_n}$.
The operator command ${}^{\gH}\dot{\vx}^{\mathrm{H}}$ is mapped to the corresponding configuration-space velocity $\dot{\vq}^{\mathrm{H}}$ using the task metric $\mM^{\mathrm{H}}$ (see \cref{sec:method:operator_leaf}).
We define the cost as a weighted sum of two terms
\begin{align}
    \label{eq:method:goal_likelihood}
    \gJ_{\mathrm{A}_n} =
    \tfrac{\delta}{\tau_1}
    \big\|\dot{\vq}^{\mathrm{A}_n}-\dot{\vq}^{\mathrm{H}}\big\|^{2}_{\mM^{\mathrm{H}}}
    +
    \tfrac{1-\delta}{\tau_2}
    \big\|\ddot{\vq}^{\mathrm{A}_n}\big\|^{2}_{\mM_n},
\end{align}
where ${\tau_1,\tau_2\in\R^+}$ are temperature hyperparameters.
The first term measures agreement with the operator's commands, as in~\cite{gopinath_2017_sa, qiao_2021_sc, guleccyuz_2025_sc}.
The second favors goals that require only a small metric-weighted correction from the current state.
Similar to the policy prior in~\cite{allenspach_2024_sa}, this gives us an intrinsic preference for goals that are nearby under the policy geometry when little operator input is available.
The gate $\delta(\cdot)$ is a shifted sigmoid of the operator input magnitude where the input is normalized to $[0,1]$ by the maximum input. 
Thus, the first term gains influence as the operator input increases, while the second dominates when little or no input is given.
Before exponentiation, each term is mean-centered across the candidate goals so that only relative differences affect the belief update.

\begin{algorithm}[t]
\captionsetup{font=small}
\small
\algrenewcommand{\alglinenumber}[1]{#1:}
\caption{\gls{bagel} planning step (\cref{fig:method:overview}).}
\label{alg:method:bagel}
\begin{algorithmic}[1]
\Require Goal candidates $\{\vg_n\}_{n=1}^N$, beliefs $b_{t-1}(\vg)$, $b_{t-1}(\alpha)$
\State Observe $\vs_t$ and the operator input.
\State Express operator input as policy leaf $\pi^{\mathrm{H}}$ \Comment{(\cref{sec:method:operator_leaf})}
\State Pull policies $\pi^{\mathrm{H}}$, $\pi^{\mathrm{A}_n}$, $\pi^{\mathrm{G}}$ back to configuration space $\gQ$
\Statex \textit{Belief update}
\State $b_t(\vg)\gets\Call{Update}{b_{t-1}(\vg),\,\gJ_{\mathrm{A}}}$ \Comment{(\cref{sec:method:goal_blending})}
\State $b_t(\alpha)\gets\Call{Update}{b_{t-1}(\alpha),\,\gJ_{\alpha}}$ \Comment{(\cref{sec:method:arbitration})}
\Statex \textit{Policy composition}
\State $\pi^{\mathrm{A}}\gets\sum_n b_t(\vg_n)\,\pi^{\mathrm{A}_n}$
\State $\pi^{\star}\gets\pi^{\mathrm{G}}+b_t(\alpha{=}0)\,\pi^{\mathrm{H}}+b_t(\alpha{=}1)\,\pi^{\mathrm{A}}$
\State Execute $\va_t^{\star}$ as reference motion \Comment{(\cref{eq:method:robot_action})}
\Function{Update}{$b_{t-1},\gJ$}
  \State Predict $\hat{b}_t$ with the transition model \Comment{(\cref{eq:method:goal_transition,eq:method:authority_transition})}
  \State Reweight $\hat{b}_t$ by the likelihood $\exp(-\gJ)$ \Comment{(\cref{eq:method:goal_likelihood,eq:method:authority_likelihood})}
  \State Regularize toward $b_{t-1}$ \Comment{(\cref{eq:method:belief_update})}
  \State \Return $b_t$
\EndFunction
\end{algorithmic}
\end{algorithm}

\subsection{Arbitrating Assistance under Uncertain Intent}
\label{sec:method:arbitration}

The goal belief $b_t(\vg_t)$ determines the relative contribution of each goal-directed policy to the assisted motion.
However, we do not directly determine the arbitration between the belief-weighted assistance and the operator's commands from $b_t(\vg_t)$.
Its confidence alone does not indicate whether autonomous assistance is appropriate~\cite{zurek_2021_situational_sa}.
Similar to prior work~\cite{nikolaidis_2017_sa}, we instead introduce a second latent variable ${\alpha_t\in\{0,1\}}$ representing the authority assigned to the autonomous behaviors.
The confidence in $b_t(\vg_t)$ biases the predicted authority level.
The agreement between the belief-weighted assistance and the operator provides evidence to correct this prediction.

We maintain a belief over the binary authority variable $\alpha$, modeled as a Bernoulli distribution.
We write the corresponding belief vector as ${\vnu_t = [\nu_{t,0},\nu_{t,1}]^\intercal}$, where ${\nu_{t,k}=b_t(\alpha=k)}$ and ${\vnu_t\in\simplex{2}}$.
The first and second entries correspond to operator and autonomous authority, respectively.
Although $\alpha$ is binary, its belief provides continuous arbitration.
Together, the goal and authority beliefs define the hierarchical policy weights
${\vw_t=\left[\nu_{t,0}, \nu_{t,1}\omega_{t,1}, \ldots, \nu_{t,1}\omega_{t,N}\right]^\intercal\in\simplex{N+1}}$.
A comparable hierarchical structure appears in~\cite{jeon_2020_sa,losey_2022_sa}, where belief-weighted goal-directed actions are blended with the operator's command through a scalar arbitration weight.
We instead model autonomous authority as a latent variable with its own transition model and observation likelihood.
If all weighted leaves shared the same task space and a common isotropic metric, their composition would reduce to the convex combination of their accelerations.
This recovers the linear arbitration commonly used in shared autonomy~\cite{dragan_2013_sa,selvaggio_2021_sa_survey}.
Linear blending also arises in probabilistic shared control as a maximum a posteriori solution under Gaussian assumptions~\cite{trautman_2015_probabilistic_sa}.
Geometric composition instead allows each leaf to influence the resulting motion according to its metric, while leaving less constrained directions to other policies.
Applying $\vw_t$ to the policy composition in \cref{eq:method:weighted_resolve} gives
\begin{equation}
    \label{eq:method:robot_action}
    \begin{aligned}
    \va_t^\star = {}&
    \left(
        \textstyle\sum_i \mM_i
        + w_{t,0}  \mM^{\mathrm{H}}
        + \sum_{n=1}^{N}w_{t,n}\mM_n
    \right)^{-1}\\
    &\quad\left(
        \textstyle \sum_i \vf_i
        + w_{t,0} \vf^{\mathrm{H}}
        + \sum_{n=1}^{N}w_{t,n}\vf_n
    \right),
    \end{aligned}
\end{equation}
where $i$ indexes the geometric leaves and $n$ the goal-directed ones.
The authority belief $b_t(\alpha)$ is updated analogously to the goal belief, i.e., by the regularized update in \cref{eq:method:belief_update} with step size $\eta^{\alpha}$, using the transition model and likelihood defined below.

\subsubsection{Transition model}
The prediction incorporates the confidence of the current goal belief $b_t(\vg)$.
We define the normalized goal confidence as ${C_t = 1 - \gH(\vomega_t)/\log N \;\in\;[0,1],}$ where $\gH(\cdot)$ is the Shannon entropy.
We map it through a sigmoid, ${\lambda_t = \sigma\!\left(s_{\alpha}(C_t+o_{\alpha})\right)}$, to obtain the transition parameter.
The authority transition matrix is then
\begin{align}
    \label{eq:method:authority_transition}
    \mT^{\alpha}_t = \tfrac{1}{2}
    \begin{bmatrix}
        2-\lambda_t & \lambda_t\\
        1-\lambda_t & 1+\lambda_t
    \end{bmatrix},
    \qquad
    \hat{\vnu}_t = (\mT^{\alpha}_t)^\intercal\vnu_{t-1}.
\end{align}
For fixed $\lambda_t$, the transition has the stationary distribution ${\vnu^{\star} = [1-\lambda_t,\lambda_t]^{\intercal}}$.
Increasing goal confidence shifts this distribution from operator toward autonomous authority.
Prior work has used the entropy of the goal belief to balance information-gathering against goal-directed actions of the autonomy~\cite{brooks_2019_balanced}.
Here, it biases the predicted authority, which the likelihood then corrects with evidence from the interaction.

\subsubsection{Likelihood}
The likelihood provides a complementary signal based on the agreement between the operator and the belief-weighted assistance.
Given $b_t(\vg)$, we first compose the goal-directed policies,
${\mM^{\mathrm{A}}_t = \textstyle\sum_{n}\omega_{t,n}\mM_{n}}$ and
${\ddot{\vq}^{\mathrm{A}}_t = (\mM^{\mathrm{A}}_t)^{-1}\textstyle\sum_{n}\omega_{t,n}\vf_{n}}$.
Over one control step, we approximate the corresponding velocity $\dot{\vq}^{\mathrm{A}}_t$ using an Euler integration step.
The resulting disagreement 
${
D_t =
\left\|
    \dot{\vq}^{\mathrm{H}}_t-\dot{\vq}^{\mathrm{A}}_t
\right\|^2_{\mM_t^{\mathrm{HA}}}
}$
with the operator command is measured under the joint metric ${\mM_t^{\mathrm{HA}}=\mM^{\mathrm{H}}+\mM^{\mathrm{A}}_t}$.
As in \cref{eq:method:gibbs_likelihood_goal}, the gate $\delta$ reduces this evidence when little or no input is provided.
We define the authority cost
\begin{align}
    \label{eq:method:authority_likelihood}
    \gJ_{\alpha}=\tfrac{\delta}{\tau_\alpha}[-D_t,D_t]^\intercal.
\end{align}
The first and second entries correspond to operator and autonomous authority, respectively.
Through the Gibbs likelihood, greater disagreement favors the operator.
Strong disagreement can shift authority toward the operator even when the goal belief is confident.
Prior work has used the agreement between the operator's command and the assistance to adjust the arbitration weight directly~\cite{song_2024_sa}.
In our work, it serves as evidence to correct the predicted authority belief $\hat{b}_t(\alpha)$.

\subsection{Analysis of Belief-Dependent Policy Composition}
\label{sec:method:analysis}

Our method generates reference motion rather than joint torques, composing multiple \glspl{gds}.
Following prior work on \gls{gds}-based motion generation~\cite{cheng_2021_rmpflow,mukadam_2020_rmpfusion,allenspach_2024_sa}, we analyze the dynamics of this policy composition.
These dynamics form a virtual mechanical system.
Our analysis considers both the belief-dependent changes in the policy weights and the operator input, which enters as an external energy port.
Tracking the generated motion on the robot is handled by the underlying controller.

For fixed weights $\vw$, each policy leaf is a \gls{gds}, and their composition is again a \gls{gds}~\cite{cheng_2021_rmpflow,mukadam_2020_rmpfusion}.
Its metric, potential, and dissipation function are 
${\mM_{\vw}=\sum_i\mM_i+\sum_j w_j\mM_j}$,
${\Phi_{\vw}=\sum_i\Phi_i+\sum_j w_j\Phi_j}$, and
${\Psi_{\vw}=\sum_i\Psi_i+\sum_j w_j\Psi_j}$, respectively.
As in~\cite{cheng_2021_rmpflow}, all potentials are lower bounded.
As constant offsets do not affect the generated motion, we shift them to be nonnegative, with each goal potential vanishing at its goal.
Here, we express all damping through convex Rayleigh dissipation functions $\Psi_j$.
For the quadratic case ${\Psi_j(\dot{\vq})=\tfrac{1}{2}\dot{\vq}^{\intercal}\mB_j\dot{\vq}}$ with ${\mB_j\succeq\mzero}$, the dissipative force reduces to ${\nabla_{\dot{\vq}}\Psi_j=\mB_j\dot{\vq}}$.
As ${\vw\in\simplex{N+1}}$ has strictly positive entries for every reachable belief, all weighted policy leaves contribute to the composition.
Similar to~\cite{cheng_2021_rmpflow}, a joint-space damping policy leaf with a positive-definite metric further ensures $\mM_{\vw}\succ\mzero$.
Without operator input ${{}^{\gH}\dot{\vx}^{\mathrm{H}}=\vzero}$, all dissipation functions are convex with a minimum at ${\dot{\vq}=\vzero}$.
Consequently, the storage function ${V_{\vw}=\tfrac{1}{2}\dot{\vq}^{\intercal}\mM_{\vw}\dot{\vq}+\Phi_{\vw}}$ satisfies ${\dot{V}_{\vw}=-\dot{\vq}^{\intercal}\nabla_{\dot{\vq}}\Psi_{\vw}\le 0}$.
The generated motion therefore dissipates the virtual energy of the composition.

The operator policy leaf carries no potential and acts through $\Psi^{\mathrm{H}}$ of the velocity error ${\ve = {}^{\gH}\dot{\vx}-{}^{\gH}\dot{\vx}^{\mathrm{H}}}$.
It enters $\dot{V}_{\vw}$ as ${-w_{t,0}\,\dot{\vq}^{\intercal}\nabla_{\dot{\vq}}\Psi^{\mathrm{H}}}$.
The chain rule gives ${\nabla_{\dot{\vq}}\Psi^{\mathrm{H}}=\left(\mJ^{\mathrm{H}}\right)^{\intercal}\nabla_{\ve}\Psi^{\mathrm{H}}(\ve)}$, with $\mJ^{\mathrm{H}}$ the Jacobian of the task map $\phi^{\mathrm{H}}$ to $\gH$.
With ${{}^{\gH}\dot{\vx}=\mJ^{\mathrm{H}}\dot{\vq}}$ and ${{}^{\gH}\dot{\vx}=\ve+{}^{\gH}\dot{\vx}^{\mathrm{H}}}$,
\begin{align*}
    -\dot{\vq}^{\intercal}\nabla_{\dot{\vq}}\Psi^{\mathrm{H}}
    =
    -\ve^{\intercal}\nabla_{\ve}\Psi^{\mathrm{H}}(\ve)
    -
    \big({}^{\gH}\dot{\vx}^{\mathrm{H}}\big)^{\intercal}\nabla_{\ve}\Psi^{\mathrm{H}}(\ve),
\end{align*}
where we omitted $w_{t,0}$ for brevity.
Strict convexity of $\Psi^{\mathrm{H}}$ with ${\nabla_{\ve}\Psi^{\mathrm{H}}(\vzero)=\vzero}$ makes the first term strictly negative for ${\ve\neq\vzero}$.
The second term has no fixed sign and represents the power exchanged with the operator.
The operator command therefore acts as an external energy port of the virtual system~\cite{van_2014_port,niemeyer_1991_stable_teleop}.
Together with the dissipation of the remaining policy leaves, the composition is passive for fixed weights, with input ${-{}^{\gH}\dot{\vx}^{\mathrm{H}}}$ and output $w_{t,0}\nabla_{\ve}\Psi^{\mathrm{H}}(\ve)$~\cite{khalil_2002_nonlinear_control}.
For a constant command, the velocity error can settle where the operator policy leaf balances the remaining policies.
The exchanged power can therefore approach a nonzero steady value.
Changes in the command can introduce new velocity error and, depending on its direction, inject energy through the external port.

A belief update changes the policy weights and therefore also the storage function.
RMPfusion addresses varying weights by augmenting the pullback with a correction term that accounts for their change~\cite{mukadam_2020_rmpfusion}.
This term requires the gradient of the weights with respect to the state.
Our weights instead depend on the observation history and remain constant between belief updates.
With $\vw_t$, the resulting change in storage across an update at time $t$ is
\begin{align}
    \label{eq:analysis:storage_jump}
    \Delta V_t
    =
    \tfrac{1}{2}\dot{\vq}^{\intercal}
    \Big(\textstyle\sum_j \Delta w_{t,j}\mM_j\Big)
    \dot{\vq}
    +
    \textstyle\sum_j \Delta w_{t,j}\Phi_j,
\end{align}
where ${\Delta w_{t,j}=w_{t,j}-w_{t-1,j}}$ is the change in the weight of policy leaf $j$.
At an update, only the weights change while $\vq$ and $\dot{\vq}$ remain unchanged.
The contributions of the unweighted geometric policy leaves are therefore identical before and after the update and cancel in the difference.
The operator policy leaf carries no potential and therefore contributes only to the metric part of \cref{eq:analysis:storage_jump}.
As the weights before and after the update lie on the simplex, ${\sum_j\Delta w_{t,j}=0}$.
The storage jump therefore depends only on differences between the weight-dependent policy leaves.

Let ${\rho_t=\tfrac{1}{2}\|\Delta\vw_t\|_1}$ denote the total variation of the policy weights and define the potential and metric spreads as
${\Delta_{\Phi}(\vq)=\max_{j,k}|\Phi_j(\vq)-\Phi_k(\vq)|}$ and ${\Delta_{\mM}=\max_{j,k}\|\mM_j-\mM_k\|_2}$.
Both terms in \cref{eq:analysis:storage_jump} have the form $\sum_j \Delta w_{t,j}s_j$, where ${s_j\in\R}$.
Since ${\sum_j\Delta w_{t,j}=0}$, subtracting any constant from $s_j$ leaves the sum unchanged.
Choosing the midpoint ${\bar{s}=\tfrac{1}{2}(\max_j s_j+\min_j s_j)}$ and denoting ${\Delta s_j=s_j-\bar{s}}$ minimizes the largest absolute deviation and gives
\begin{align*}
    \big|\textstyle\sum_j\Delta w_{t,j}s_j\big|
    = \big|\textstyle\sum_j\Delta w_{t,j}\Delta s_j\big|
    \le \rho_t\big(\textstyle\max_j s_j-\min_j s_j\big),
\end{align*}
as ${\max_j|s_j-\bar{s}|}$ equals half the spread of the $s_j$.
Applying this bound to ${s_j=\Phi_j(\vq)}$ bounds the potential contribution.
For ${s_j=\tfrac{1}{2}\dot{\vq}^{\intercal}\mM_j\dot{\vq}}$, the inequality ${|\dot{\vq}^{\intercal}(\mM_j-\mM_k)\dot{\vq}|\le\|\mM_j-\mM_k\|_2\|\dot{\vq}\|^2}$ gives the metric contribution.
Combining both results in
${
    |\Delta V_t| \le \rho_t 
    \left( \Delta_{\Phi}(\vq) + \tfrac{1}{2}\Delta_{\mM}\|\dot{\vq}\|^2 \right).
}$
The bound shows that the storage change depends on the variation in policy weights and the differences between leaf potentials and metrics.
It remains finite when the potentials, metrics, and velocities are bounded over the reachable states.

The hierarchical weighting $\vw_t$ separates the two belief updates.
A product rule for the difference of $\nu_{t,1}\omega_{t,n}$ splits each weight change into a contribution of the authority belief and one of the goal belief.
With ${\sum_n\omega_{t,n}=1}$ and ${\nu_{t,1}\le 1}$, the total variation satisfies ${\rho_t \le \rho_t^{\alpha}+\rho_t^{\vg},}$ where ${\rho_t^{\alpha}=\tfrac{1}{2}\|\Delta\vnu_t\|_1}$ and ${\rho_t^{\vg}=\tfrac{1}{2}\|\Delta\vomega_t\|_1}$.
The goal belief affects the policy weights only in proportion to the authority assigned to the autonomous assistance.

Writing ${V_t=V_{\vw_t}(\vq,\dot{\vq})}$ for the storage of the current composition, the two contributions combine over an interval containing the update times $t_1,\dots,t_K$ to
\begin{align*}
    \begin{aligned}
    &V_{t_K}-V_{t_0}\le
    -\textstyle \int_{t_0}^{t_K}\!\!\big({}^{\gH}\dot{\vx}^{\mathrm{H}}\big)^{\intercal}
      w_{t,0}\nabla_{\ve}\Psi^{\mathrm{H}}(\ve)\,\mathrm{d}t
    + \sum_{k=1}^{K}\Delta V_{t_k}.
    \end{aligned}
\end{align*}
The first term is the work exchanged through the operator.
The second collects the storage jumps at the belief updates, each bounded by the corresponding weight variation $\rho_{t_k}$.
Step sizes $\eta^{\vg}$ and $\eta^{\alpha}$ control how strongly new evidence changes the respective beliefs and thereby the storage variation introduced by the composition.
Thus, operator input and belief-dependent changes in the policy weights are the two mechanisms through which virtual energy can enter the composition.
	

\section{Experiments and Results}
\label{sec:result}
\begin{figure*}[t]
  \centering
  \includegraphics[width=0.95\textwidth]{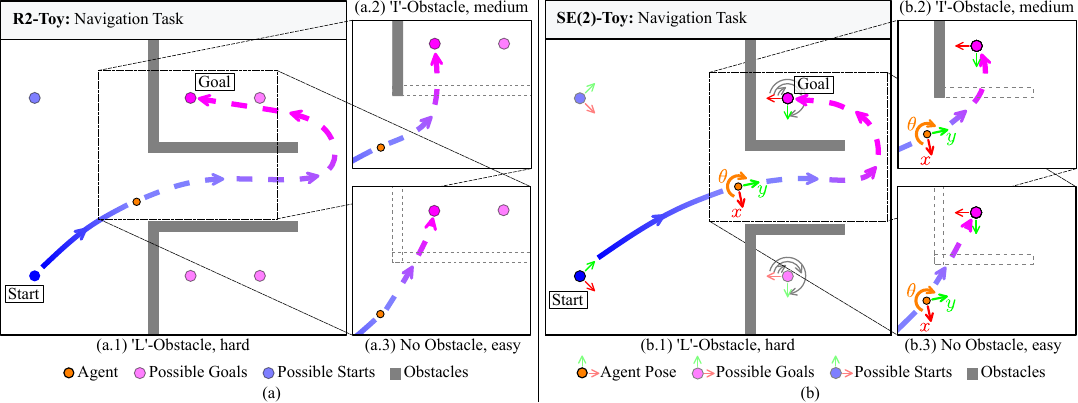}
  \caption{
    Point-mass navigation tasks \acrshort{r2toy} \textbf{(a)} and \acrshort{se2toy} \textbf{(b)}.
    The operator steers the point mass (orange) from one of two randomly selected start locations (blue) to a randomly selected goal (purple).
    Three obstacle configurations of increasing difficulty are shown: \textit{No Obstacle} (a.3, b.3), \textit{I-Obstacle} (a.2, b.2), and \textit{L-Obstacle} (a.1, b.1), with obstacles in gray.
    \textbf{(a)} State and action spaces are $\R^2$, with four possible goal locations.
    \textbf{(b)} Both are extended to $SE(2)$, where the operator must match position and orientation.
    Eight goal poses are defined across two positions, each with four orientations separated by $90^\circ$.
  }
  \label{fig:experiments:toy-env-overview}
\end{figure*}
%

To evaluate our shared-autonomy method we conduct simulation and real-robot studies, comparing it to ablations and baselines, by addressing the following experimental questions:
\begin{enumerate}[label=\textbf{RQ\ \arabic*}, wide=0pt]
    \item How does task performance change with increasing task complexity?\label{rq:performance}
    \item How consistent is task performance across operators?\label{rq:consistency}
    \item How well does the assisted motion align with operator intent, and how does this relate to operator effort?\label{rq:alignment}
    \item How well does performance transfer from simulation to the real robot?\label{rq:sim2real}
    \item Does the method reduce workload and improve first-time operators' qualitative experience?\label{rq:qualitative}
\end{enumerate}

\subsection{Experimental Design}
We begin with an expert study in simulation.
Six operators familiar with the system perform tasks of increasing complexity, ranging from 
point-mass navigation to 
robot manipulation.
Simulation allows us to evaluate the method without the additional effects of real-world perception and control.
Using multiple operators also allows us to examine consistency across users.
This stage addresses \labelcref{rq:performance,rq:consistency,rq:alignment}.
We then conduct a real-robot user study with \num{18} participants using a Franka Robotics FR3.
We assess whether the performance trends observed in simulation carry over to the real robot and whether the method reduces workload and improves perceived usability.
This stage addresses \labelcref{rq:sim2real,rq:qualitative}.

\subsubsection{Expert Study}
Six participants from our lab, all experienced in teleoperation and familiar with the method, participated in the experiments.
Before evaluation, they practiced unassisted teleoperation on each task, followed by the assisted methods in random order.
Each method was practiced for up to five trials per task.
For point-mass navigation, familiarization was restricted to the obstacle-free setting, so operators encountered obstacle configurations for the first time during evaluation.
We first consider point-mass navigation tasks with increasing environment and action-space complexity to investigate goal ambiguity and obstacle-induced local minima.
The tasks vary in obstacle configuration and whether the agent controls position in $\R^2$ or pose in $SE(2)$ (see \cref{fig:experiments:toy-env-overview}).

\begin{itemize}[romanparagraphs]
\item \textit{\gls{r2toy}.}
The agent moves in $\R^2$ from one of two starting positions toward one of four possible goals.
Three obstacle configurations are considered.
In \textit{No Obstacle}, the direct path is unobstructed, and the operator primarily resolves goal ambiguity.
In \textit{I-Obstacle}, a bar-shaped obstacle introduces a local minimum that may require operator intervention.
In \textit{L-Obstacle}, the operator must steer against myopic guidance to escape a more challenging local minimum.
Planning runs at \SI{30}{\hertz}.
Success requires remaining within an $\ell_2$-distance of $0.3$ from the target for $50$ consecutive steps.
Collision or exceeding $1000$ steps constitutes failure.

\item \textit{\gls{se2toy}.}
This task extends \gls{r2toy} to $SE(2)$, requiring the agent to match both position and orientation.
Eight candidate goal poses are defined across two positions and four orientations separated by $90^\circ$.
Start and goal poses are randomly selected, and the same obstacle configurations and simulation frequency are used.
Success requires remaining within an $\ell_2$-distance of $0.3$ and a heading error of $5^\circ$ from the target for $50$ consecutive steps, with the same collision and timeout conditions.

We additionally consider two $SE(3)$ manipulation tasks with
multiple valid solution strategies and greater precision requirements.
Operators command local end-effector velocities mapped to joint motion through differentiable kinematics.
Both tasks use a state machine for grasping, placing, and recovery, with assistance adapted to each phase and transitions determined by the observed gripper state.

\begin{figure*}[t]
    \centering
    \includegraphics[width=0.95\textwidth]{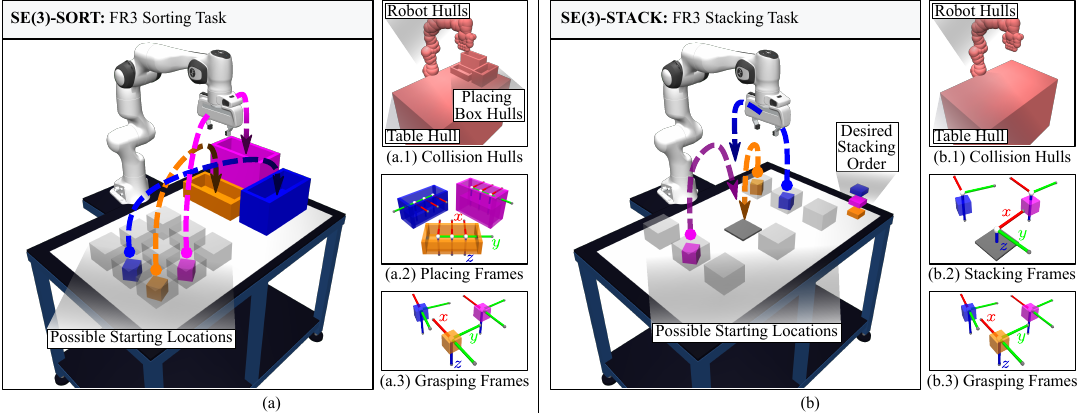}
    \caption{
        Manipulation tasks with three cubes on a 7-DoF FR3 robot.
        \textbf{(a)} \acrshort{se3sort}: the cubes must be sorted into matching target boxes, starting from randomly selected locations on a $3\times3$ grid.
        Cube colors identify the targets to the operator only.
        \textbf{(b)} \acrshort{se3stack}: the cubes must be stacked on a placement plate in an order shown only to the operator.
        Panels \textbf{(a.1, b.1)} show the collision hulls, \textbf{(a.2, b.2)} the placing and stacking frames, and \textbf{(a.3, b.3)} the grasping frames.
        The robot is approximated by spheres, the table and target boxes by box hulls.
        Already-placed cubes are excluded from collision avoidance.
      }
    \label{fig:experiments:manipulation-overview}
\end{figure*}

\item \textit{\gls{se3sort}.}
Three cubes are randomly placed on a $3\times3$ table grid and must be transferred into matching target boxes (see \cref{fig:experiments:manipulation-overview}).
Cube colors identify the correct targets to the operator but are unavailable to the autonomy.
Each target box provides multiple placement candidates to accommodate different grasp poses.
Collision avoidance uses convex hull approximations of the table and target boxes and spheres along the robot links.
A trial succeeds when all cubes are correctly placed within \SI{90}{\second}; collision or timeout constitutes failure.
Planning runs at \SI{60}{\hertz}.

\item \textit{\gls{se3stack}.}
The task uses the same robot and table setup as \gls{se3sort}. 
The operator must stack three cubes in an order drawn randomly at the start of each trial and unknown to the autonomy.
The desired stacking order is shown via markers in the upper-right corner of the scene (see \cref{fig:experiments:manipulation-overview}).
This task introduces precise placement and changing workspace constraints as the stack grows.
Already-placed cubes are excluded from obstacle avoidance to allow contact during stacking, requiring corrective operator input to prevent unintended collisions.
Success requires completing the stack within \SI{120}{\second}, with stacking precision measured by \acrlong{tcc}.
Planning runs at \SI{60}{\hertz}.
\end{itemize}

\textit{Simulation implementation.}
The point-mass environments are implemented in JAX~\cite{jax_2018_github}, while manipulation tasks use MuJoCo~\cite{todorov_2012_mujoco} with MJX for robot kinematics.
Operators use an Xbox controller in all tasks and can switch camera views during manipulation to reduce depth ambiguity.

\subsubsection{Real-Robot User Study}
\begin{figure}[t]
  \centering
  \includegraphics[width=0.95\linewidth]{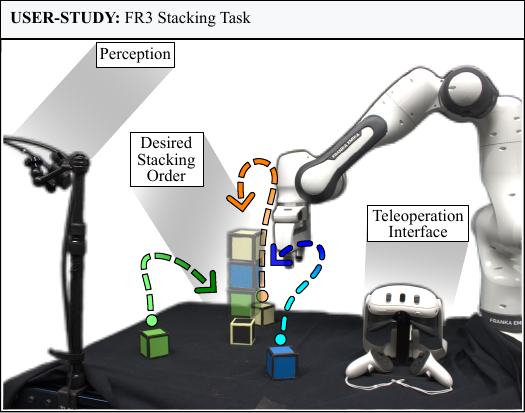} 
  \caption{
    Real-robot setup for the \gls{ustudy}.
    \num{18} participants teleoperate a $7$-DoF FR3 using a VR controller to provide desired end-effector twists while observing the robot directly.
    Cube pose estimates are obtained from RGB images using FoundationPose~\cite{wen_2024_foundationpose}.
    The desired stacking order is shown to participants and remains fixed across trials but is unknown to the autonomy.
    The semi-transparent stack illustrates this order, with dashed arrows connecting each cube to its target position.
    The initial cube positions are randomized for each trial, and the stack is built on a fixed black base cube.
  }
  \label{fig:experiments:panda-u-study-overview}
\end{figure}

The real-robot study introduces perception noise and control latency and allows us to assess perceived workload and usability (see \cref{fig:experiments:panda-u-study-overview}).
For this, we recruited \num{18} participants from our institute and personal networks, aged \num{18}--\num{35} (\num{12} male, \num{6} female), with varying robotics experience and no prior knowledge of the evaluated methods.
Participation was voluntary, informed consent was obtained, and the study was approved by the ethics committee of the authors’ institution.
Participants operated the robot from a safe distance.
Demographic and experience data were self-reported and collected under pseudonymous identifiers, with the option not to disclose. No further personally identifiable information was retained.
On a five-point scale, we collected the median self-reported experience with teleoperation (\num{1}), assisted teleoperation (\num{1}), gaming (\num{4}), and VR (\num{2}), as well as confidence with VR controllers (\num{3.5}).

For our study, each participant completed six \gls{se3stack} trials per method in a within-subject design.
The stacking order was fixed per participant but unknown to the autonomy, while cube positions were randomized for each trial.
Trials ended upon stack completion or after \SI{180}{\second}. 
Trials without a completed stack counted as failures in \acrlong{tsr} and were assigned the full duration in \acrlong{tct}. 
Knocking over the stack did not end a trial, as operators could rebuild within the time limit.
The first three trials per method served as familiarization, and the remaining three as evaluation.
Methods were labeled A, B, and C, with each of the six possible presentation orders assigned to three participants.
Participants completed the questionnaires described in \cref{exp:metrics} after each method.

\textit{Real-robot implementation.}
Participants provided desired end-effector twists through Meta Quest 3 VR controllers.
Robot state estimation combined FR3 proprioception with RGB-camera cube pose estimates from FoundationPose~\cite{wen_2024_foundationpose}.
Low-level control used a joint impedance controller~\cite{pro_2026_crisp}.

\subsection{Methods, Ablations, and Baselines}
\label{exp:baselines}
Our method combines geometric policy composition, goal inference, and belief-based operator-autonomy arbitration.
Because published implementations differ in policy representation, task space, and low-level control, we isolate these design choices within a common \acrshort{rmp} framework rather than directly comparing implementations.
We analyze the following methods:
\begin{itemize}
  \item \textit{\acrshort{bagel}} is our proposed method (\cref{sec:method}), combining belief-weighted goal-policy composition with belief-based arbitration between operator input and autonomous assistance.
  \item \textit{\acrshort{bagelmap}} replaces belief-weighted goal-policy composition with \gls{map} selection of the most likely goal, leaving both belief updates unchanged.
  \item \textit{\acrshort{bagelfixed}} uses the same belief-weighted geometric composition but assigns equal nominal authority to operator input and autonomous assistance.
  \item \textit{\acrshort{bagelobs}} uses belief-weighted autonomous goal policies but treats operator input only as evidence for goal inference, restricting robot motion to the composed autonomous behaviors.
  \item \textit{\acrshort{teleop}} uses only the operator's velocity-tracking \gls{rmp} leaf, providing a reference for unassisted teleoperation.
  \item \textit{\acrshort{irmp}} is a fully autonomous baseline that infers goals using only the metric-weighted correction cost (\cref{sec:method}), without directional agreement with operator input.
  \item \textit{\acrshort{gtrmp}} is a fully autonomous baseline with access to the true goal, serving as an oracle.
\end{itemize}
The three ablations correspond to the main aspects discussed in our related work: 
\begin{itemize*}[romaninline]
\item the role of operator input (\acrshort{bagelobs}), 
\item policy composition under goal uncertainty (\acrshort{bagelmap}), and 
\item adaptive allocation of authority (\acrshort{bagelfixed}).
\end{itemize*}
All methods use the same underlying \acrshort{rmp} leaves where applicable, including goal attraction for each candidate goal, signed-distance-based obstacle avoidance, and task-space smoothness.
Both belief updates use fixed step sizes $\eta^{\vg}$ and $\eta^{\alpha}$, shared across methods that employ the corresponding beliefs.
For the FR3-tasks, the methods additionally use joint-space smoothness leaves and a low-weight target joint configuration leaf to maintain high manipulability.

\subsection{Metrics}
\label{exp:metrics}
We evaluate the methods described in \cref{exp:baselines} using a combination of quantitative performance measures and qualitative user assessments.
Quantitative metrics address task performance, motion quality, and operator behavior relevant for \crefrange{rq:performance}{rq:sim2real}.
Qualitative measures capture perceived workload and usability relevant for \labelcref{rq:qualitative}.

%

\subsubsection{Quantitative Metrics}
\begin{itemize*}[romaninline,font=\itshape]
\item \Acrfull{tsr} is the fraction of trials completed within the time limit and without collision, aggregated across operators.
\item \Acrfull{tct} measures completion time in steps for point-mass tasks and seconds for FR3 tasks, assigning unsuccessful trials the maximum allowed time.
\item \Acrfull{tcc} measures stacking precision in \gls{se3stack} through horizontal and vertical deviations between stacked objects
\begin{align*}
    &\textstyle
    \gL_{\rm TCC} = \frac{1}{3}\sum_{i=0}^{2}
    \left[\max\!\left(0,\, \max_{j\in\{x,y\}} \left(r_{j}^i\right)\right) + r_{z}^i\right],
\end{align*}
where ${r_{j}^i= |\Delta p^{i}_j| + c^{i}_j}$ and ${{r_{z}^i= |\Delta p^{i}_z - c^{i}_z}|}$. 
Here, $\Delta\vp^i$ denotes the relative displacement expressed in the lower object's frame, between the placement plate and first cube for ${i=0}$, and between consecutive cubes for ${i\in\{1,2\}}$.
The offsets $c_j^i$ account for object dimensions and the upper object's relative orientation.
The horizontal penalty is zero when the upper object's projected bounding box fits within the lower object's top surface, while the vertical penalty measures deviation from the ideal stacking height.
\pairedromanitem \Acrfull{ts} and \acrfull{qs} measure the root mean square of acceleration estimated from finite differences of velocity in task space and joint space, respectively.
\item \Acrfull{oe} uses the mean magnitude of commanded operator velocity as a proxy for operator effort, ${\gL_{\rm OE} = \frac{1}{T}\sum^{T}_{t=1}||\vu_{{\rm des}_t}||}$.
\item \Acrfull{al} measures the mean cosine similarity between operator commands and robot velocity
\begin{equation*}
    \textstyle
    \gL_{\rm AL} = \frac{1}{T_u}\sum_{t=1}^T 
    \mathrm{1}_{\|\vu_{{\rm des}_t}\|>0}~
    \frac{{\vv_t}^{\intercal} \vu_{{\rm des}_t}}
    {\|\vv_t\|\|\vu_{{\rm des}_t}\|}.
\end{equation*}
Here, $T_u$ counts time steps with nonzero operator input. 
Higher values indicate greater directional agreement.
\item \Acrfull{oc} measures the mean cosine similarity between consecutive operator commands
\begin{equation*}
    \textstyle \gL_{\rm OC} = \frac{1}{T_{c}}\sum_{t=2}^T 
    \mathrm{1}_{\|\vu_{{\rm des}_t}\|>0}
    \frac{{\vu_{{\rm des}_{t-1}}}^{\intercal} \vu_{{\rm des}_t}}
    {\|\vu_{{\rm des}_{t-1}}\|\|\vu_{{\rm des}_t}\|}.
\end{equation*}
Here, $T_c$ counts consecutive time steps with nonzero operator input. 
Higher values indicate more consistent steering.
\end{itemize*}

\begin{figure}[t]
  \centering
  \includegraphics[width=0.95\linewidth]{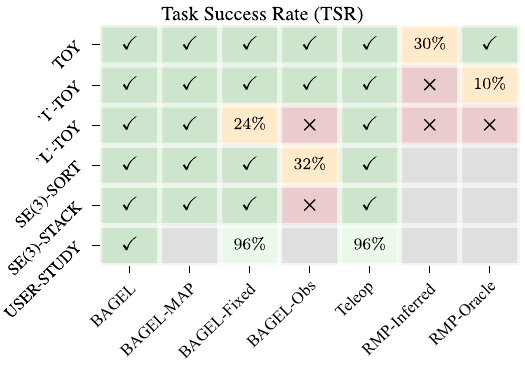}
  \caption{
    \Acrlong{tsr} across all evaluation stages.
    Checkmarks indicate full task success, numerical values indicate partial success rates, and crosses indicate complete failure.
    Gray cells indicate methods not evaluated in the corresponding task.
  }
  \label{fig:experiments:success-rates}
\end{figure}
%

\begin{figure*}[t]
  \centering
  \includegraphics[width=0.95\linewidth]{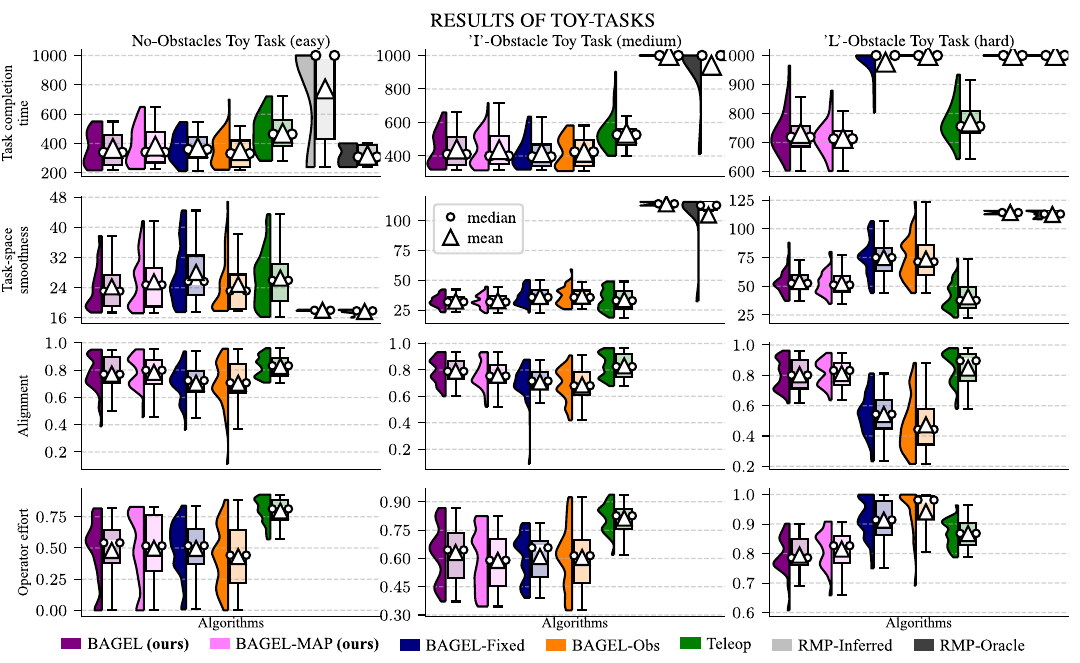}
  \caption{
    Expert study results for \acrshort{r2toy} and \acrshort{se2toy}, aggregated across both environments and all trials from six operators.
    Columns show the three complexity levels (\textit{No Obstacle}, \textit{I-Obstacle}, and \textit{L-Obstacle}), and rows show \acrlong{tct}, \acrlong{ts}, \acrlong{al}, and \acrlong{oe}.
    Methods are color-coded: \acrshort{bagel} (purple), \acrshort{bagelmap} (magenta), \acrshort{bagelfixed} (blue), \acrshort{bagelobs} (orange), \acrshort{teleop} (green), \acrshort{irmp} (light gray), and \acrshort{gtrmp} (dark gray).
    Violins show the distributions, with embedded boxplots indicating the mean, median, and interquartile range.
    \Acrshort{bagel} and \acrshort{bagelmap} consistently achieve shorter \acrlong{tct}, lower \acrlong{oe}, and higher \acrlong{al} than the other assisted methods across all levels of complexity.
  }
  \label{fig:experiments:toy-aggregated_results}
\end{figure*}
%

\begin{figure*}[t]
  \centering
  \includegraphics[width=0.95\linewidth]{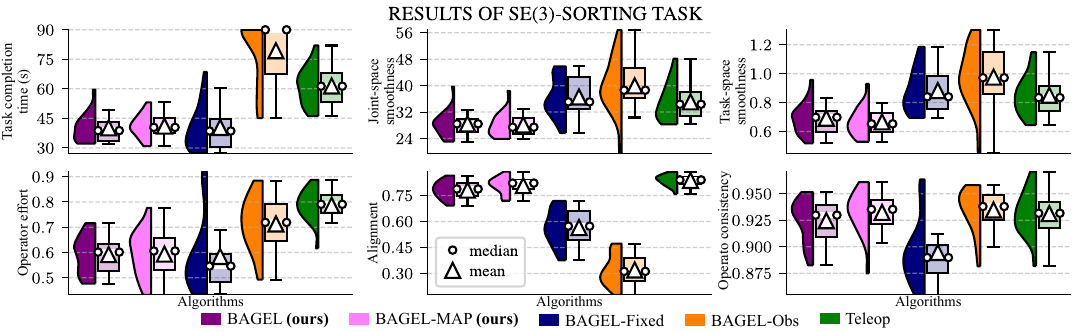}
  \caption{
    Expert study results for \acrshort{se3sort}, aggregated across all trials from six operators.
    The top row shows \acrlong{tct}, \acrlong{qs}, and \acrlong{ts}; the bottom row shows \acrlong{oe}, \acrlong{al}, and \acrlong{oc}, from left to right.
    Methods are color-coded: \acrshort{bagel} (purple), \acrshort{bagelmap} (magenta), \acrshort{bagelfixed} (blue), \acrshort{bagelobs} (orange), and \acrshort{teleop} (green).
    Violins show the distributions, with embedded boxplots indicating the mean, median, and interquartile range.
  }
  \label{fig:experiments:se3-sorting-results}
\end{figure*}
%

\subsubsection{Qualitative Measures}\label{sec:qualitativemeasures}
We collect four types of qualitative feedback.
First, an inverted version of the \Acrfull{nasatlx}~\cite{moroney_1992_nasa_tlx,hart_1988_nasa_tlx} assesses perceived workload across six dimensions:
\begin{itemize*}[romaninline]
\item \textit{mental demand (I-MD)},
\item \textit{physical demand (I-PD)},
\item \textit{time pressure (I-TD)},
\item \textit{performance (PER)},
\item \textit{effort (I-EFF)}, and
\item \textit{frustration (I-FL)}.
\end{itemize*}
The inverted scale ranges from $1$ (least favorable) to $10$ (most favorable).
Second, we use a \Acrfull{cueq} to assess aspects of the shared-autonomy experience on a scale from $1$ to $10$:
\begin{itemize*}[romaninline]
\item \textit{Control Level (Q-CL)}: I felt in control of what the robot was doing,
\item \textit{Assistance Level (Q-AL)}: The robot's actions matched what I wanted to do,
\item \textit{Trust Level (Q-TL)}: I trusted the robot to help me during the task,
\item \textit{Security Level (Q-SL)}: I felt safe while the robot was assisting me,
\item \textit{Predictability Level (Q-PL)}: I could easily predict what the robot would do next,
\item \textit{Preference Level (Q-Pref)}: I would choose this control mode for similar tasks,
\item \textit{Enjoyment Level (Q-EL)}: It was fun to use the system, and
\item \textit{Transparency Level (Q-TRL)}: I understood why the robot acted the way it did.
\end{itemize*}
The assistance-specific items Q-AL, Q-TL, and Q-TRL are collected only for \gls{bagel} and \acrshort{bagelfixed}, as they presuppose autonomous assistance.
Participants complete both questionnaires after finishing all trials of each method.
Third, after completing all three methods, participants rank them from first to third by overall preference.
Fourth, they may optionally explain their ranking in free-text comments.
These comments are grouped post hoc into recurring themes by the first author.
The resulting counts are descriptive and do not constitute a formal thematic analysis.

\subsection{Results}
\label{exp:results}
We first report the expert study results for the point-mass navigation and manipulation tasks, addressing \labelcref{rq:performance,rq:consistency,rq:alignment}.
We then analyze the authority transition kernel.
Finally, we present the real-robot user study, addressing \labelcref{rq:sim2real,rq:qualitative}. 

\subsubsection{Point-Mass Navigation Tasks}
In \cref{fig:experiments:success-rates,fig:experiments:toy-aggregated_results}, we summarize the results for \gls{r2toy} and \gls{se2toy}, aggregated across environments and operators.
The fully autonomous \acrshort{irmp} and \acrshort{gtrmp} serve as references for smoothness and task completion time.

\begin{itemize}[romanparagraphs]
\item \textit{Task performance scales with complexity (\labelcref{rq:performance,rq:consistency}).}
In the \textit{No Obstacle} setting, all teleoperation methods achieve full \acrlong{tsr}, showing that they can resolve goal ambiguity without obstacles.
Across these methods, \acrlong{tct} increases with environment complexity.
The largest differences occur in the \textit{L-Obstacle} setting, where \acrshort{bagelobs} fails completely and \acrshort{bagelfixed} achieves only $24\%$ success.
Both methods struggle to overcome the influence of the underlying goal-reaching policies.
\acrshort{bagelobs} relies entirely on their weighted composition and cannot escape the resulting local minima.
For \acrshort{bagelfixed}, constant blending keeps the point mass close to the convex hull of candidate goals.
In contrast, \gls{bagel}, \acrshort{bagelmap}, and \acrshort{teleop} maintain full \acrlong{tsr}.
Both assisted methods also achieve shorter average \acrlong{tct} than \acrshort{teleop} across all difficulty levels.
The fully autonomous \acrshort{irmp} achieves only $30\%$ success in the \textit{No Obstacle} setting because its goal inference favors nearby candidates without operator input.
Although \acrshort{gtrmp} knows the true goal and has a short \acrlong{tct} without obstacles, its success rate drops to $10\%$ in the hardest setting.
Its myopic goal-reaching policy cannot escape obstacle-induced local minima.

\item \textit{Assisted motion aligns with operator intent (\labelcref{rq:alignment,rq:consistency}).}
Without obstacles, smoothness is comparable across teleoperation methods, while \gls{bagel} and \acrshort{bagelmap} achieve higher \acrlong{al} than the other assisted methods, approaching \acrshort{teleop}.
All assisted methods also require less \acrlong{oe} than \acrshort{teleop}.
As the environment becomes more complex, the \acrlong{ts} metric increases across methods, indicating less smooth motion.
The fully autonomous baselines show particularly large increases as their policies oscillate near local minima.
\acrshort{bagelobs} and \acrshort{bagelfixed} also exhibit greater increases in the \acrlong{ts} metric and decreases in \acrlong{al} than \gls{bagel} and \acrshort{bagelmap}, which remain closer to \acrshort{teleop}.
In the \textit{L-Obstacle} setting, \acrlong{oe} for \acrshort{bagelobs} and \acrshort{bagelfixed} even exceeds that of \acrshort{teleop}, indicating greater operator input despite assistance.
In contrast, \gls{bagel} and \acrshort{bagelmap} maintain lower \acrlong{oe} across all difficulty levels.

\item \textit{\gls{bagel} and \acrshort{bagelmap} perform comparably in low-dimensional tasks.}
Across the evaluated metrics and difficulty levels, both methods show similar performance.
This suggests that resolving goal ambiguity through a hard \gls{map} selection is sufficient for these low-dimensional tasks, motivating their comparison in the manipulation experiments.
\end{itemize}


\subsubsection{\acrshort{se3sort}}
\Cref{fig:experiments:success-rates,fig:experiments:se3-sorting-results} show the \acrlong{tsr} and the trial-level metrics for \gls{se3sort}, respectively.

\begin{itemize}[romanparagraphs]
\item \textit{Task performance in high-dimensional manipulation (\labelcref{rq:performance,rq:consistency}).}
\Gls{bagel} and \acrshort{bagelmap} achieve full \acrlong{tsr} with a short \acrlong{tct} and the lowest values for the \acrlong{ts} and \acrlong{qs} metrics.
In contrast, \acrshort{bagelobs} achieves only $32\%$ success.
Although it can grasp the cubes, it frequently becomes trapped in local minima near the placing boxes (see \cref{fig:experiments:manipulation-overview}).
The successful trials exploit the obstacle avoidance fields generated by the collision hulls of these boxes.
\acrshort{bagelfixed} also achieves full \acrlong{tsr}, as the operator input helps overcome these local minima.
Its \acrlong{tct} is comparable to that of \gls{bagel} and \acrshort{bagelmap}, although it exhibits higher values for the \acrlong{ts} and \acrlong{qs} metrics.
\acrshort{teleop} achieves full success with a \acrlong{tct} similar to that of \acrshort{bagelfixed}.

\item \textit{Assisted motion and operator intent (\labelcref{rq:alignment,rq:consistency}).}
\Gls{bagel} and \acrshort{bagelmap} achieve high \acrlong{al} and \acrlong{oc}, close to \acrshort{teleop}.
\acrshort{bagelfixed} shows lower \acrlong{al} and \acrlong{oc}, suggesting reduced agreement with operator intent and more changes in operator input direction.
It also exhibits higher values for the \acrlong{ts} and \acrlong{qs} metrics.
\acrshort{bagelobs} has the lowest \acrlong{al} and highest values for the \acrlong{ts} and \acrlong{qs} metrics, consistent with its difficulty reaching the placing poses.
It requires less \acrlong{oe} than \acrshort{teleop}, possibly because operators reduce their input when the autonomy makes little progress.
\end{itemize}


\subsubsection{\acrshort{se3stack}}
\begin{figure*}[t]
  \centering
  \includegraphics[width=0.95\linewidth]{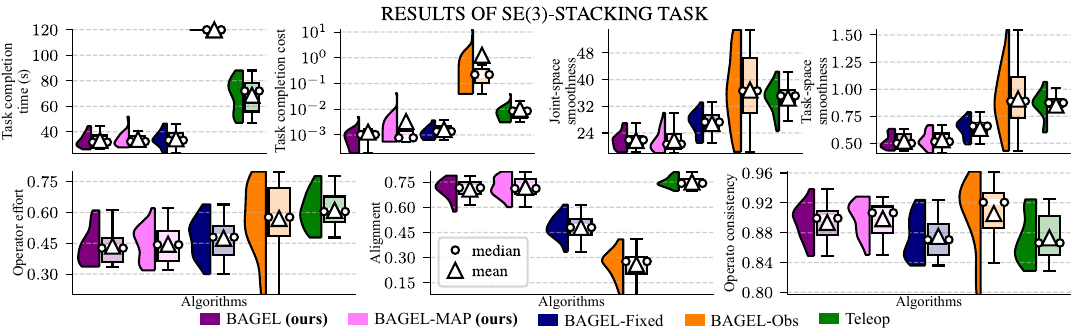}
  \caption{
    Expert study results for \acrshort{se3stack}, aggregated across all trials from six operators.
    The top row shows \acrlong{tct}, \acrlong{tcc}, \acrlong{qs}, and \acrlong{ts}; the bottom row shows \acrlong{oe}, \acrlong{al}, and \acrlong{oc}, from left to right.
    The \acrlong{tcc} axis uses a logarithmic scale.
    Methods are color-coded: \acrshort{bagel} (purple), \acrshort{bagelmap} (magenta), \acrshort{bagelfixed} (blue), \acrshort{bagelobs} (orange), and \acrshort{teleop} (green).
    Violins show the distributions, with embedded boxplots indicating the mean, median, and interquartile range.
  }
  \label{fig:experiments:se3-stacking-results}
\end{figure*}

\Cref{fig:experiments:success-rates,fig:experiments:se3-stacking-results} show the \acrlong{tsr} and the trial-level metrics for \gls{se3stack}, respectively.

\begin{itemize}[romanparagraphs]
\item \textit{Task performance and precision in high-dimensional manipulation (\labelcref{rq:performance,rq:consistency}).}
\Gls{bagel}, \acrshort{bagelmap}, and \acrshort{bagelfixed} achieve full \acrlong{tsr} with lower \acrlong{tcc} and shorter \acrlong{tct} than \acrshort{teleop}.
\Gls{bagel} achieves slightly lower \acrlong{tcc} than \acrshort{bagelmap} and \acrshort{bagelfixed}.
As this task does not require escaping pronounced local minima, constant blending is sufficient for \acrshort{bagelfixed} to complete the task.
\acrshort{bagelobs} fails completely because its motion is restricted to the encoded autonomous policies, which do not account for already-stacked cubes.
\acrshort{teleop} achieves full \acrlong{tsr} but has the highest \acrlong{tcc}, possibly reflecting the difficulty of judging depth through the screen-based interface.

\item \textit{Assisted motion and operator intent (\labelcref{rq:alignment,rq:consistency}).}
\Gls{bagel} and \acrshort{bagelmap} maintain high \acrlong{al} and \acrlong{oc}, close to \acrshort{teleop}.
\acrshort{bagelfixed} shows lower \acrlong{al}, consistent with the sorting results, and higher values for the \acrlong{ts} and \acrlong{qs} metrics.
This suggests that constant blending can oppose the operator's intended motion even when task success is maintained.
\acrshort{bagelobs} has the lowest \acrlong{al}, consistent with its complete task failure.
All three methods with direct operator control and autonomous assistance achieve lower \acrlong{oe} than \acrshort{teleop}, although \acrshort{bagelfixed} requires slightly more input than \gls{bagel} and \acrshort{bagelmap}.
\end{itemize}

\subsubsection{Analysis of the Transition Model}
The expert study evaluates adaptive arbitration in terms of task performance and operator behavior but does not show how authority evolves during a task.
We therefore examine the authority transition kernel under goal resolution, goal changes, and obstacle avoidance to further investigate \labelcref{rq:alignment}.
A single expert operator performs six trials per condition across three settings in \gls{r2toy}.
The \textit{Multi-Goal No Obstacle} setting extends \textit{No Obstacle} by introducing a goal switch after the initial goal is reached.
We compare three approaches to arbitration. The first two use a confidence-independent $\kappa$-transition model and the confidence-dependent kernel (see \cref{eq:method:goal_transition,eq:method:authority_transition}, respectively). The third uses the fixed arbitration of \acrshort{bagelfixed}.

\begin{itemize}[romanparagraphs]
\item \textit{Goal resolution.}
In the \textit{No Obstacle} setting, the confidence-dependent kernel shifts authority toward autonomy as goal ambiguity is resolved and the operator stops providing input.
In contrast, the $\kappa$-kernel approaches the fixed arbitration of \acrshort{bagelfixed} rather than transferring full authority to autonomy.

\item \textit{Adaptability to goal changes.}
In the \textit{Multi-Goal No Obstacle} setting, the confidence-dependent kernel reduces operator authority after the initial goal is resolved and increases it again when the new goal introduces ambiguity.
It does not return full authority to the operator, as the point mass remains within the convex set of goals and autonomous guidance remains useful.
The $\kappa$-kernel responds less distinctly and again converges toward \acrshort{bagelfixed}.

\item \textit{Obstacle avoidance.}
In the \textit{L-Obstacle} setting, the confidence-dependent kernel increases operator authority when the operator must deviate from goal-directed guidance to avoid the obstacle.
Authority shifts back toward autonomy once the obstacle is passed and operator input ceases.
The $\kappa$-kernel shows no comparable obstacle-dependent response.
It also requires operator input over a longer portion of the episode when only goal ambiguity must be resolved, although input duration is comparable when obstacle avoidance requires active steering.
\end{itemize}

Across all settings, the $\kappa$-kernel does not transfer full authority to autonomy.
Its authority likelihood depends on disagreement $D_t$ and either favors the operator or provides no evidence.
Authority can therefore return to autonomy only through the prediction.
The confidence-dependent kernel instead biases predicted authority toward autonomy as goal confidence increases, while allowing the likelihood to override this prediction when the operator disagrees with the assistance.

\subsubsection{\acrshort{ustudy}}
\begin{figure*}[t]
  \centering
  \includegraphics[width=0.95\linewidth]{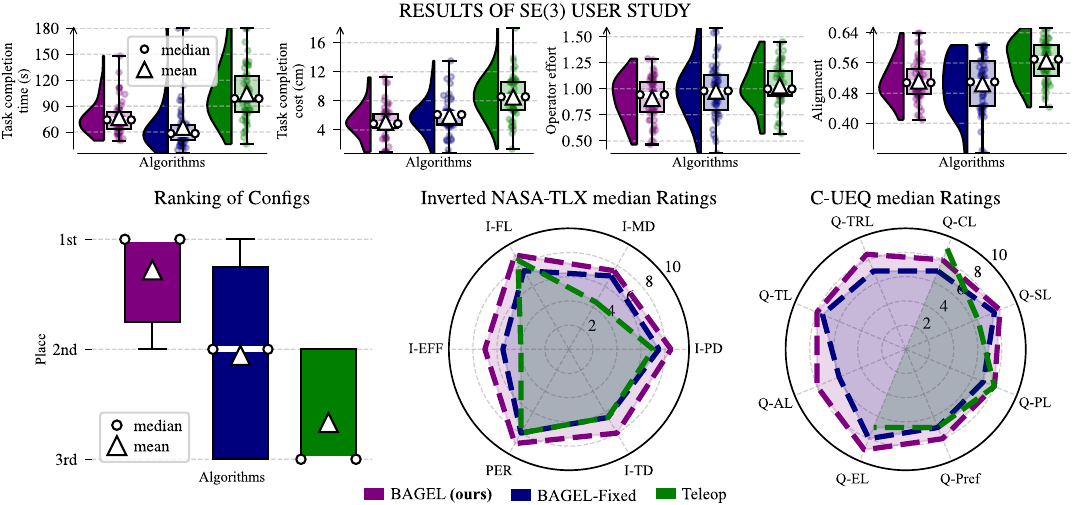}
  \caption{
    User study results on the real robot with \num{18} participants: \acrshort{bagel} (purple), \acrshort{bagelfixed} (blue), and \acrshort{teleop} (green).
    Objective metrics \acrlong{tct}, \acrlong{tcc}, \acrlong{oe}, and \acrlong{al} are shown as raincloud plots, with violins giving the estimated distributions.
    Qualitative measures (see \cref{sec:qualitativemeasures} for acronym definitions) are two polar plots of median ratings, one for the \acrlong{nasatlx} and one for the \acrlong{cueq}; assistance-specific \acrlong{cueq} items are not collected for \acrshort{teleop}.
    The ranking plot shows the distribution of assigned places per method.
    Boxes indicate the mean, median, and interquartile range throughout.
    Objective performance is comparable between \acrshort{bagel} and \acrshort{bagelfixed}, while \acrshort{bagel} receives the most first-place rankings and higher qualitative ratings than \acrshort{bagelfixed}.
  }
  \label{fig:experiments:ustudy-results}
\end{figure*}

Based on the expert-study results, we restrict the \gls{ustudy} to three conditions to limit participant fatigue during sessions lasting approximately \SI{1.5}{\hour}.
We exclude \acrshort{bagelobs} because it fails when the autonomous policies cannot accommodate the required motion.
As \gls{bagel} and \acrshort{bagelmap} performed comparably in the expert study, and the weighted composition is the formulation under study, we retain \gls{bagel}.
The \gls{ustudy} therefore compares \gls{bagel} with \acrshort{bagelfixed} to isolate the effect of belief-based arbitration, and with \acrshort{teleop} to evaluate the overall benefit of autonomous assistance.
\Cref{fig:experiments:ustudy-results} summarizes the objective and qualitative results of the \gls{ustudy}.

\begin{itemize}[romanparagraphs]
\item \textit{Sim2Real Transfer (\labelcref{rq:sim2real,rq:performance}).}
All three methods transferred from simulation to the real robot.
\Gls{bagel} completed every evaluation trial, while \acrshort{bagelfixed} and \acrshort{teleop} both had a \acrlong{tsr} of \num{96}\% (see \cref{fig:experiments:success-rates}).
As in the expert study, both assisted methods achieved shorter \acrlong{tct} and lower \acrlong{tcc} than \acrshort{teleop}.
\Gls{bagel} achieved the lowest \acrlong{tcc}, while \acrshort{bagelfixed} achieved the shortest \acrlong{tct}.
\Acrlong{oe} was slightly lower for both assisted methods than for \acrshort{teleop}, although the distributions overlap substantially.
Unlike in simulation, \acrlong{al} was similar for \gls{bagel} and \acrshort{bagelfixed}, and both remained below \acrshort{teleop}, as assistance modifies the commanded motion.
Overall, the performance trends observed in simulation largely carried over to the real robot, but the objective metrics did not clearly distinguish the two assisted methods.

\item \textit{Workload and perceived usability (\labelcref{rq:qualitative}).}
Of the \num{18} participants, \num{13} ranked \gls{bagel} first, while none ranked \acrshort{teleop} first.
A Friedman test showed a significant difference in preference rankings across the three methods (${p < 0.001}$).
Post-hoc Wilcoxon signed-rank tests with Bonferroni correction (${\alpha = 0.017}$) showed that \gls{bagel} was significantly preferred over both \acrshort{teleop} (${p < 0.001}$) and \acrshort{bagelfixed} (${p = 0.016}$).
\acrshort{bagelfixed} tended to be ranked above \acrshort{teleop}, although this difference was not significant after correction (${p = 0.047}$).
%
\begin{figure*}[t]
\centering
\includegraphics[width=0.95\linewidth]{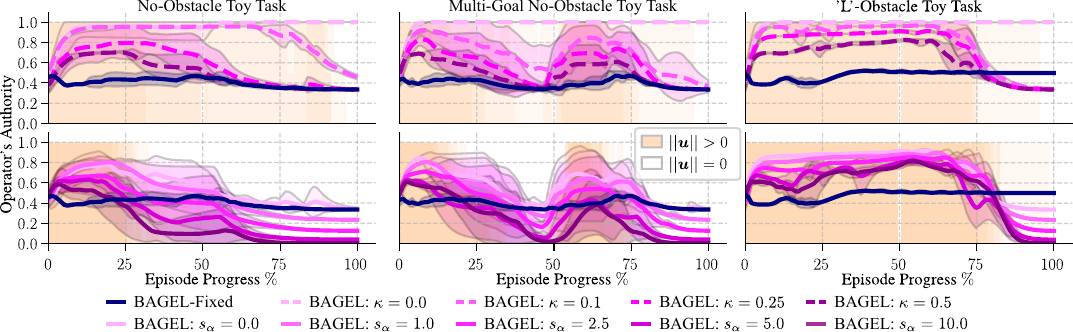}
\caption{
  Analysis of the authority transition \cref{eq:method:authority_transition} across three settings in \gls{r2toy}.
  Columns show \textit{No Obstacle}, \textit{Multi-Goal No-Obstacle}, and \textit{L-Obstacle}.
  X-axis shows normalized episode progress; Y-axis shows operator authority, normalized norm of the belief-weighted operator metric $\mM^{\mathrm{H}}$, from full autonomy ($0$) to full operator control ($1$).
  Background: orange where the operator provides input (${\|\vu\|>0}$), white otherwise.
  Upper row uses a $\kappa$-kernel of the same form as the goal transition \cref{eq:method:goal_transition}, with ${\kappa\in\{0.0,0.1,0.25,0.5\}}$.
  Lower row uses the confidence-dependent kernel $\mT^{\alpha}$, with ${s_\alpha\in\{0.0,1.0,2.5,5.0,10.0\}}$ and ${o_\alpha=0.5}$; both are compared against \acrshort{bagelfixed} (blue).
  Goal transition parameters are identical, so the curves differ only in the authority transition.
  For ${\kappa=0.0}$, the kernel loses rank and authority remains with the operator.
  }
\label{fig:experiments:toy-transition-kernel-operator}
\end{figure*}
\Cref{fig:experiments:ustudy-results} shows the per-item medians of the \acrlong{nasatlx} and \acrlong{cueq}.
\Gls{bagel} achieved the highest median on \num{12} of the \num{14} items and tied with \acrshort{teleop} on predictability (Q-PL).
Only the feeling of control (Q-CL) was highest for \acrshort{teleop} (\num{9.0} vs.\ \num{8.0} for \gls{bagel}).
The largest differences from \acrshort{teleop} appeared in mental demand and effort.
We also compared the composite scores across methods.
For the inverted \acrlong{nasatlx} (higher values indicate lower workload), workload differed significantly across the three methods (${p = 0.025}$).
Participants reported significantly lower workload with \gls{bagel} than with \acrshort{teleop} (${p < 0.001}$).
\acrshort{bagelfixed} tended to reduce workload compared with \acrshort{teleop}, but this difference was not significant after correction (${p = 0.037}$).
\Gls{bagel} and \acrshort{bagelfixed} did not differ significantly (${p = 0.156}$).
The assistance-independent \acrlong{cueq} composite also differed significantly between the methods (${p = 0.033}$).
\Gls{bagel} was rated significantly higher than \acrshort{teleop} (${p = 0.013}$), while the other differences were not significant.
On the assistance-specific composite, which applies only to the two assisted methods, \gls{bagel} was also rated significantly higher than \acrshort{bagelfixed} (${p = 0.047}$).

\item \textit{Participant comments (\labelcref{rq:qualitative}).}
After completing all conditions and ranking the methods, participants could optionally explain their preferences in free-text comments.
Participants were shown only the labels A, B, and C and were not told which method was proposed by the authors.
The first author grouped the comments into recurring themes after the study.
The resulting counts are descriptive and do not constitute a formal thematic analysis.
Eight of the \num{18} participants mentioned unwanted assistance, difficulty overriding the robot, or collisions under \acrshort{bagelfixed}.
Five participants explicitly described greater control, responsiveness, or easier redirection with \gls{bagel}.
Seven participants highlighted the benefits of autonomous assistance, particularly for grasping, positioning, and alignment, while six described unassisted teleoperation as demanding or less efficient.
One participant described \gls{bagel} as more intuitive because it ``waited for my inputs, locked in and helped,'' while another reported having to ``fight a bit more'' against \acrshort{bagelfixed}.
Individual participants also described \acrshort{bagelfixed} as faster or more predictable, and three reported difficulties with \gls{bagel} itself.
These comments provide additional context for the qualitative ratings, particularly the balance between useful autonomous assistance and the ability to retain control over the robot.
\end{itemize}


%


\section{Discussion}
\label{sec:discussion}
Our evaluation combines an expert study in simulation across increasing task complexity with a real-robot study involving operators unfamiliar with the method.
Together, they indicate that belief-based arbitration preserves the benefits of autonomous assistance while allowing the operator to redirect the robot when needed.

The ablations reveal complementary limitations.
\acrshort{bagelobs}, which treats the operator only as evidence, cannot deviate from the motion generated by the autonomous policies and fails when the task requires motion outside those behaviors.
\acrshort{bagelfixed} retains direct operator control and achieves a \acrlong{tsr} of 100\% in sorting and stacking, showing that geometric composition with fixed authority can be sufficient for task completion.
However, its fixed authority weight cannot adjust the influence of conflicting autonomous guidance and is associated with lower \acrlong{al} and less smooth motion in both task and joint space.
In the more challenging obstacle settings, this limitation also reduces the \acrlong{tsr}.
These results highlight the limitations of observer-based methods and fixed arbitration~\cite{javdani_2015_sa,javdani_2018_sa,maeda_2022_sa,gottardi_2022_sc}.
Adaptive arbitration is therefore an important factor in the performance differences (\labelcref{rq:performance,rq:consistency}).

We note that \Gls{bagel} and \acrshort{bagelmap} perform comparably throughout the expert study.
One possible explanation for the similar performance is that the goal belief concentrates on a single candidate early in the trial.
In that case, belief-weighted composition and \gls{map} selection produce similar commands.
Their behavior may differ under sustained goal ambiguity, which the evaluated tasks rarely induce.

The alignment results further illustrate the effect of fixed arbitration.
In the manipulation tasks, \acrshort{bagelfixed} achieves lower \acrlong{al} than \gls{bagel} despite completing the tasks, indicating greater disagreement between the robot's motion and operator input.
Its lower \acrlong{oc} also suggests that operators change their input direction more frequently.
In the hardest point-mass setting, \acrshort{bagelfixed} and \acrshort{bagelobs} require more operator input than \acrshort{teleop}, showing that assistance can increase rather than reduce \acrlong{oe}.
Overall, participants reported similar difficulties on the real robot.  Out of \num{18}, \num{8} mentioned unwanted assistance, difficulty overriding the robot, or collisions under \acrshort{bagelfixed}.
Notably, \acrshort{teleop} received a better frustration rating than \acrshort{bagelfixed}, suggesting that assistance can become counterproductive when it does not yield sufficiently to operator input.

The real-robot study reproduces the simulation trends.
Compared with unassisted teleoperation, autonomous assistance shortens \acrlong{tct} and improves stacking precision, as reflected in lower \acrlong{tcc}. Adaptive and fixed arbitration achieve comparable objective performance.
Nevertheless, \num{13} of the \num{18} participants ranked \gls{bagel} first, and participants reported lower workload with \gls{bagel} than with \acrshort{teleop}.
A similar preference for operator control has been reported for hard handover, where autonomous primitives are paused during operator intervention despite comparable objective performance~\cite{maeda_2022_sa}.
Our findings suggest that continuous belief-based arbitration may provide a similar benefit without requiring a hard switch.
The shorter \acrlong{tct} and higher \acrlong{tcc} of \acrshort{bagelfixed} may reflect a trade-off. Persistent goal-directed assistance can accelerate transfer motion while interfering with precise placement.
This interpretation is consistent with the reported collisions but would require a more detailed trajectory analysis to confirm.

Although \acrshort{bagelfixed} uses a constant authority weight, participants did not rate it as more predictable than \gls{bagel}.
A fixed weight does not necessarily make the resulting robot motion easy to anticipate when autonomous guidance conflicts with operator input.
Conversely, belief-based authority changes over time but responds to the operator's behavior, potentially making the resulting motion easier to anticipate.

\subsection{Limitations}
Our framework currently relies on handcrafted assisting policies, predefined candidate goals, and a state machine for task phases such as grasping and placing.
Extending it to unstructured tasks would require more expressive policies.
Possible extensions include learning state-dependent \glspl{rmp}~\cite{rana_2020_rmpflow,li_2021_rmp2} or composing more general policies~\cite{urain_2023_cep}.
However, composing policies such as diffusion policies~\cite{yoneda_2023_sa_il_diffusion,sun_2025_sc_il_consistency,wang_2025_inference} may require sampling or optimization instead of a closed-form solution.
Such policies also do not directly provide the Riemannian metrics required by our formulation.
Similarly, goals outside the predefined set cannot receive autonomous assistance~\cite{zurek_2021_situational_sa}.
Task-phase inference could replace the handcrafted state machine~\cite{tanwani_2018_generalizing}.
Furthermore, arbitration currently acts on the full end-effector pose.
Some participants reported difficulty overriding the assisted orientation or placement height, suggesting that separate arbitration of translation and rotation could improve control~\cite{bowman_2023_sa}.

The \gls{rmp} framework is myopic and represents obstacle avoidance through soft policies rather than hard safety constraints.
It therefore cannot guarantee collision avoidance.
The formulation further assumes known workspace geometry and differentiable kinematics.
Predictive shared autonomy~\cite{jabbour_2026_mpc_sa,broad_2019_mpc_sa} or planning over reactive policy compositions~\cite{hansel_2023_hipbi,le_2023_hipot} could address some of these limitations.
Our stability analysis bounds the changes in stored energy associated with discrete belief updates but does not eliminate them.
The belief-update step sizes are fixed. 
Adapting them based on the relative entropy between consecutive beliefs could provide stronger control over these energy changes.

The expert study involves \num{6} experienced operators and reports descriptive results without statistical testing.
The real-robot study includes \num{18} participants recruited from our institute and personal networks, limiting generalizability.
It evaluates only one manipulation task, so whether the observed performance and subjective preferences extend to other real-world tasks remains open.
The sample size also limits sensitivity to smaller differences between the assisted methods.
Although \gls{bagel} was significantly preferred over \acrshort{bagelfixed} and received higher assistance-specific ratings, differences in the workload and assistance-independent usability composites were not statistically significant.
The comparison with \acrshort{bagelmap} is also limited to simulation.
Participants completed only a few trials with each method, so the results primarily reflect initial use.
One participant reported difficulty understanding \gls{bagel}'s changing authority and feeling less in control.
Explicit feedback on the current authority level, and longer-term studies of how familiarity affects perceived control, could address this.
The current evaluation is also limited to single-arm teleoperation, while multi-arm or whole-body systems introduce additional control and inference challenges.


\section{Conclusion}
\label{sec:conclusion}

We presented \acrfull{bagel}, a shared-autonomy framework that combines Bayesian goal inference, belief-weighted geometric policy composition, and adaptive control authority.
By incorporating operator input as evidence of intent and as a direct control policy, \gls{bagel} allows operators to redirect the robot when autonomous guidance is insufficient.
We analyzed the composition as a virtual mechanical system, established passivity under fixed policy weights, and bounded changes in stored energy due to belief updates.
Experiments in planar navigation and $SE(3)$ manipulation showed high success rates across increasingly complex settings.
In a real-robot study with \num{18} participants, \gls{bagel} achieved objective performance comparable to fixed arbitration but was preferred by most participants.
This preference highlights the value of adapting control authority to operator behavior even when task performance is similar.


% ...

\bibliographystyle{styles/IEEEtran}
\bibliography{bibs/references_with_dois}


\end{document}